\documentclass{article}
\usepackage[table]{xcolor}
\usepackage{microtype,graphicx,booktabs,amsmath,amssymb}
\usepackage{mathrsfs,multirow,comment,changepage,arydshln}
\usepackage{enumitem,pifont,overpic,subcaption}
\usepackage{hyperref}
\usepackage[preprint]{icml2027}
\usepackage{xurl}
\usepackage{adjustbox}
\usepackage{placeins}
\usepackage{float}
\usepackage{cleveref}
\icmltitlerunning{From Generalization to Adaptation}

\newcommand{\drop}[1]{\textsuperscript{\scriptsize\ensuremath{\downarrow}#1\%}}

\newcommand{\myPara}[1]{%
\noindent\textbf{#1}%
}

\crefname{equation}{Eq.}{Eqs.}
\crefname{section}{Sect.}{Sects.}
\Crefname{section}{Sect.}{Sects.}
\crefname{figure}{Fig.}{Figs.}
\Crefname{figure}{Fig.}{Figs.}
\crefname{table}{Tab.}{Tabs.}
\Crefname{table}{Tab.}{Tabs.}
\crefname{appendix}{}{Appendixes}
\Crefname{appendix}{}{Appendixes}

\newcommand{\res}[2]{#1{\scriptsize\ensuremath{\,\pm\,}#2}}
\newcommand{\bestres}[2]{\textbf{#1}{\scriptsize\ensuremath{\,\pm\,}#2}}

\AtBeginEnvironment{algorithmic}{\fontsize{8}{10}\selectfont}
\newcommand{\State}{\STATE}
\newcommand{\Require}{\REQUIRE}
\newcommand{\Ensure}{\ENSURE}
\newcommand{\For}{\FOR}
\newcommand{\EndFor}{\ENDFOR}
\newcommand{\Return}{\textbf{return}}
\begin{document}
\twocolumn[
\icmltitle{From Generalization to Adaptation: \\ Rolling-Origin Subject-Specific Continual Learning for EEG Foundation Models}
\begin{icmlauthorlist}
\icmlauthor{Baijia Yu}{}\unskip\textsuperscript{1,2,$\ast$}\quad
\icmlauthor{Kanglei Zhou}{}\unskip\textsuperscript{1,$\ast$}\quad
\icmlauthor{Dongyang Li}{}\unskip\textsuperscript{1}\quad
\icmlauthor{Liyuan Wang}{}\unskip\textsuperscript{1,$\dagger$}
\par\smallskip{\small 
\textsuperscript{1} Tsinghua University \quad \textsuperscript{2} University of Electronic Science and Technology of China
}
\par{\small 
\textsuperscript{$\ast$}These authors contributed equally. \textsuperscript{$\dagger$}Corresponding author: \texttt{liyuanwang@tsinghua.edu.cn}.
}
\end{icmlauthorlist}
\vskip 0.3in
]
\makeatletter
{\let\thefootnote\relax\footnotetext{\Notice@String}}
\icml@noticeprintedtrue
\makeatother

\begin{abstract}
Electroencephalography (EEG) foundation models have shown promising transferability across downstream decoding tasks, yet most studies focus on cross-subject generalization or static within-subject evaluation. In practice, EEG systems are often used repeatedly by the same individual, requiring sustained adaptation to temporally evolving subject-specific signals. In this work, we study multi-block within-subject EEG adaptation from a continual learning perspective. We show that preserving chronological structure is essential, as temporal disruption changes the causal evaluation structure and can overestimate
practical adaptation performance. To this end, we introduce a rolling-origin benchmark for continual within-subject EEG adaptation, which preserves temporal structure and enables reproducible evaluation of fixed-label EEG decoding under within-subject temporal drift. We further propose \textbf{R}olling-\textbf{O}rigin \textbf{S}ubject-specific \textbf{A}daptation (\textbf{ROSA}), a continual adaptation framework for pretrained EEG encoders. ROSA combines context-specific low-rank adapters for plastic updates, a lightweight router for task-free context selection, and raw-EEG-free head consolidation for stability across blocks. Experiments on three datasets show that ROSA consistently outperforms representative CL baselines, achieving relative gains of at least 4.88\%, 2.67\%, and 1.68\% on BCI2a, ISRUC, and HMC, respectively. These results highlight the potential of continual within-subject adaptation for long-term personalized EEG foundation models.
\end{abstract}

\section{Introduction}

\begin{figure}[!tbp]
    \centering
    \includegraphics[width=1.0\linewidth]{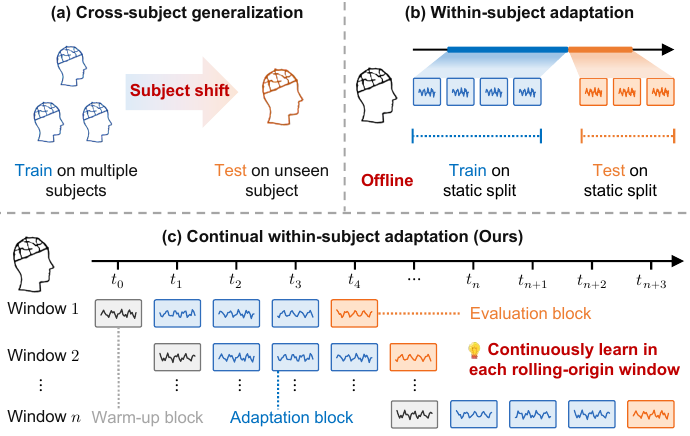}
    \caption{
    \textbf{Setting comparison.}
    \subref{fig:setting_comparison-a} Cross-subject generalization trains on multiple source subjects and evaluates on an unseen target subject, mainly testing robustness to subject shift.
    \subref{fig:setting_comparison-b} Static within-subject adaptation updates the model on a fixed prefix of a target subject and evaluates on a held-out static split.
    \subref{fig:setting_comparison-c} Our continual within-subject adaptation follows a rolling-origin protocol, where the model is updated on past blocks and evaluated on the next future block, better reflecting personalized EEG deployment.
    }
    \label{fig:setting_comparison}
    \phantomsubcaption\label{fig:setting_comparison-a}
    \phantomsubcaption\label{fig:setting_comparison-b}
    \phantomsubcaption\label{fig:setting_comparison-c}
\end{figure}

Electroencephalography (EEG) has become a core modality for brain-computer interfaces (BCIs), neurorehabilitation, and cognitive monitoring, owing to its non-invasive nature and high temporal resolution. Recent advances in EEG foundation models have substantially improved EEG decoding by learning transferable representations~\cite{yang2023biot,jiang2024labram}. Despite this progress, prevailing evaluation protocols still emphasize cross-subject generalization (see \cref{fig:setting_comparison-a}) or static within-subject evaluation (see \cref{fig:setting_comparison-b}), which only partially reflects practical deployment: an EEG system is often used repeatedly by the same individual over an extended period rather than applied once as a population-level model. Therefore, the model must not only inherit broadly transferable EEG representations, but also refine them as user-specific data accumulate over time. Meanwhile, repeated recalibration imposes a substantial burden on long-term BCI users, and within-subject EEG distributions may drift due to electrode repositioning, fatigue, cognitive-state fluctuations, and other physiological or environmental variations~\cite{shenoy2006towards,li2010application,lotte2018review,giles2022transfer}. These properties make long-term personalized EEG deployment fundamentally different from the static evaluation settings that still dominate current EEG benchmarks.

Continual learning (CL) offers a natural framework for sequential adaptation, yet current setups for EEG remain largely oriented toward cross-subject generalization. For example, the recent BrainUICL~\cite{zhou2025brainuicl} treats newly arriving subjects as CL tasks and aims to generalize to unseen subjects. In contrast, we focus on continual adaptation along the timeline of a specific target user: whether an EEG foundation model can improve as user-specific data accumulate over time. This subject-specific setting is more aligned with long-term personalized EEG systems and can exploit individual structure that may be diluted in population-level transfer. More broadly, recent surveys on CL for physiological signals have highlighted the need for realistic benchmarks that reflect long-term monitoring and adaptation beyond zero-shot generalization~\cite{li2024physioCLsurvey}. However, existing formulations rarely examine how performance evolves under repeated within-subject updates, leaving raw-EEG-free CL under within-subject temporal drift largely under-explored in EEG-oriented tasks.

To address this gap, we study \textbf{continual within-subject EEG adaptation} (see \cref{fig:setting_comparison-c}), where learning proceeds over a non-stationary EEG stream from the same user rather than a sequence of fully independent tasks or subjects~\cite{delange2022continual,vandeven2022three}. A key observation is that \textbf{temporal order} is a significant challenge in subject-specific adaptation: compared with randomly shuffled sample distributions, preserving this inherent property leads to a noticeable performance drop. Meanwhile, many EEG decoding problems retain a fixed label space while the input distribution evolves over time. We therefore formulate a \emph{rolling-origin within-subject benchmark}, in which chronologically ordered EEG segments serve as sequential evaluation contexts with shared labels and drifting input distributions. These contexts are not assumed to be intrinsic task identities, but provide controlled evaluation units that preserve temporal structure and approximate within-subject non-stationarity in a reproducible manner. Under this protocol, the model is incrementally updated on past EEG segments and evaluated on the immediately subsequent unseen segment, with the evaluation origin progressively advanced along the subject timeline. This design respects the temporally evolving nature of single-subject EEG signals, avoids reliance on deployment-time identities, and remains aligned with fixed-label EEG decoding problems such as motor imagery recognition and sleep staging~\cite{roy2019deep,craik2019deep}.

Building on this setting, we propose \textbf{R}olling-\textbf{O}rigin \textbf{S}ubject-specific \textbf{A}daptation (\textbf{ROSA}), a CL framework for pretrained EEG foundation models under multi-block within-subject drift. ROSA is designed to balance plasticity, stability, and task-free inference without storing raw EEG segments. For flexible adaptation, ROSA assigns each temporal context a dedicated low-rank adapter slot within selected attention layers of a frozen pretrained backbone, enabling lightweight context-specific updates while preserving shared EEG representations. For task-free inference, ROSA performs distribution-guided soft routing in a
frozen reference space to select relevant temporal contexts without requiring
test-time block identities. For stability, ROSA stores compact per-context class statistics to regularize historical feature structure and consolidate the output head using synthetic representations sampled from stored distribution statistics. Together, these components enable ROSA to adapt to newly observed temporal regimes while maintaining stability across all earlier contexts.

Extensive experiments across multiple EEG datasets demonstrate that ROSA achieves consistently strong performance under multi-block continual within-subject adaptation. ROSA consistently outperforms representative causal CL baselines, with
relative improvements of at least 4.88\%, 2.67\%, and 1.68\% on BCI2a, ISRUC,
and HMC, respectively, highlighting the benefit of combining subject-specific adaptation with temporally structured learning. These results suggest that EEG foundation models should be evaluated not only
for cross-subject generalization, but also for continual user-specific adaptation over time.

Our contributions are threefold. First, we introduce a rolling-origin benchmark for continual within-subject EEG adaptation, which preserves the chronological structure of single-subject EEG streams under fixed-label temporal drift. Second, we propose a CL framework for pretrained EEG backbones that retains block-specific snapshots, consolidates a shared head without raw EEG, and retrieves the snapshots without block identity. Third, ROSA consistently outperforms representative causal CL baselines in all nine settings.
 
\section{Related Work}

\myPara{EEG Foundation Models and Subject Adaptation.}
Recent years have witnessed growing interest in large-scale pretraining for EEG signals, where models are trained on broad corpora to learn transferable representations across datasets, subjects, and recording setups~\cite{yang2023biot,jiang2024labram,elouahidi2025reve}. In parallel, EEG research has long studied adaptive BCI classifiers,
covariate-shift correction, stationary representations, transfer learning, and
cross-session alignment, and robust neural-semantic alignment to mitigate
subject- and session-level
non-stationarity~\cite{shenoy2006towards,li2010application,samek2012stationary,jayaram2016transfer,he2020transfer,lotte2018review,giles2022transfer,zhou2026proca}. More recently, parameter-efficient fine-tuning (PEFT) strategies~\cite{hu2022lora} have also been explored to adapt pretrained backbones to downstream decoding tasks. However, these adaptation paradigms are predominantly \emph{one-shot} or \emph{offline}: they typically assume that target-domain data are available as a fixed adaptation set, rather than arriving sequentially along the timeline of a specific user. Thus, they do not directly address repeated within-subject adaptation, where the model must update repeatedly under temporally evolved EEG data.

\myPara{Continual Learning (CL).}
CL studies how models can be updated sequentially under distribution shift while mitigating catastrophic forgetting~\cite{delange2022continual,vandeven2022three}. Representative methods include regularization-based~\cite{kirkpatrick2017overcoming,aljundi2018mas}, replay-based~\cite{buzzega2020dark,rebuffi2017icarl}, and architecture-based~\cite{rusu2016progressive,serra2018hat} ones. In the era of pretrained foundation models, these ideas have been combined with PEFT by constructing task-specific prompts, adapters, or LoRA modules while keeping the backbone largely frozen~\cite{wang2022sprompts,wang2023hide,wu2025sdlora}. However, existing CL methods are usually developed for generic visual or language benchmarks with explicit task splits, task identities, or replay data, whereas long-term EEG deployment involves fixed-label decoding, within-subject temporal drift, and practical constraints on storing raw physiological data. These modality- and deployment-specific constraints make it necessary to rethink both the benchmark evaluation and adaptation mechanism for pretrained EEG models. Our work addresses this gap by introducing a rolling-origin benchmark and a raw-EEG-free CL framework tailored to personalized deployment of EEG foundation models.

\section{Continual Within-Subject EEG Adaptation}
\label{sec:benchmark}

\begin{figure}[t]
    \centering
    \includegraphics[width=\linewidth]{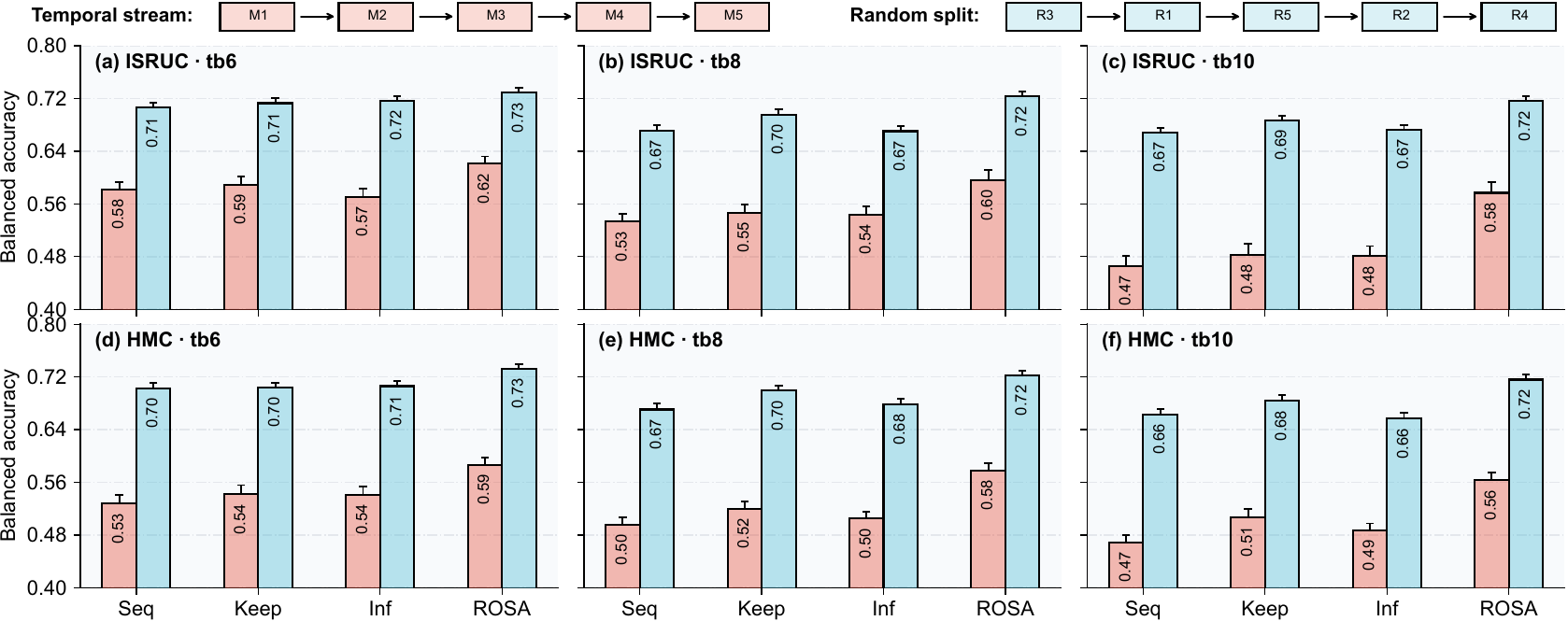}
    \caption{
    \textbf{Temporal disruption overestimates adaptation performance.}
    Chronological and randomized within-subject partitions are compared using the
    same subjects and the same number of temporal blocks. Randomization shuffles
    samples before block construction, allowing later-timeline data to enter the
    training prefix and thereby altering the causal structure. The higher
    randomized accuracy indicates that temporal disruption can overestimate practical
    adaptation performance, while the lower chronological accuracy reveals the
    limitations of simple pretrained adaptation under within-subject temporal EEG
    drift.
    }
    \label{fig:prelim_temporal}
\end{figure}

\myPara{Static Evaluation Mismatch.}
Pretrained EEG adaptation is commonly evaluated with a static target-user set
collected before testing \cite{wang2025cbramod}. While this protocol is useful for measuring
target-domain transfer, it does not capture how user-specific data become
available in long-term personalized deployment. In practice, recordings from
the same user arrive sequentially over time, so the model must \textbf{adapt causally}
from past observations to future signals rather than benefit from a temporally
mixed target-user set.

\myPara{Continual Within-Subject Adaptation.}
For a target subject \(s\), we denote the chronologically ordered EEG stream as
\(\mathcal{D}^{(s)}=\{(x_i,y_i,t_i)\}_{i=1}^{N_s}\), where \(x_i\) is an EEG
segment, \(y_i\in\mathcal{Y}^{(s)}\) is its label, and \(t_i\) denotes its
position on the subject timeline. Unlike conventional CL \cite{delange2022continual}, which mainly models class- or task-level shifts, EEG
continual adaptation also involves non-semantic physiological drift, where the
same labels may correspond to gradually changing subject-specific signal
distributions. Existing EEG CL settings \cite{zhou2025brainuicl} often define sequential tasks
by different subjects or sessions, which supports population-level transfer but
does not fully reflect long-term personalized deployment. We instead fix the
target subject and label space to study how a model accumulates user-specific
knowledge while tracking temporal drift.

\myPara{Rolling-Origin Protocol.}
To turn this practical deployment scenario into a reproducible benchmark, we
partition each subject timeline into \(B\) chronologically ordered temporal
blocks \(\mathcal{M}^{(s)}_1,\mathcal{M}^{(s)}_2,\ldots,\mathcal{M}^{(s)}_B\),
where \(B\) controls the temporal granularity and each block is a contiguous
window of EEG segments. For history length \(L\), origin
\(o\in\{1,\ldots,B-L-1\}\) uses
\(\mathcal{W}^{(s)}_o=\mathcal{M}^{(s)}_o\) for warm-up,
\(\mathcal{H}^{(s)}_o=\{\mathcal{M}^{(s)}_{o+1},\ldots,
\mathcal{M}^{(s)}_{o+L}\}\) for adaptation, and
\(\mathcal{F}^{(s)}_o=\mathcal{M}^{(s)}_{o+L+1}\) for evaluation. The model is
reinitialized at each origin, and the complete window advances by one block to
form multiple independent causal runs.

\myPara{Impact of Temporal Disruption.}
We first examine the effect of disrupting temporal order in within-subject EEG
adaptation. \cref{fig:prelim_temporal} compares chronological streams with
randomized within-subject partitions on ISRUC and HMC. Randomized partitions
lead to substantially higher balanced accuracy for the same baselines, but the
gain arises from a changed causal structure: after shuffling, later recordings
may enter the training prefix and provide information unavailable in real
deployment. Therefore, randomization does not merely simplify the split; it
changes the adaptation problem and can overestimate practical performance.

\myPara{Limitations under Chronological Drift.}
When chronological order is preserved, simple pretrained adaptation pipelines,
such as Head-Only and SeqLoRA, show clear performance degradation in
\cref{fig:prelim_temporal}. This suggests that the difficulty is not merely
limited adaptation capacity, but the sequential nature of within-subject EEG
drift. Effective adaptation in this setting requires a learner to remain
responsive to newly observed temporal regimes, preserve accumulated
subject-specific knowledge, and make predictions without relying on explicit
context identities.

\section{Our Method}
\label{sec:method}

Motivated by the above analysis, we propose
\textbf{R}olling-\textbf{O}rigin \textbf{S}ubject-specific
\textbf{A}daptation (\textbf{ROSA}), an innovative framework for continual within-subject
EEG adaptation.

\begin{figure}[!t]
    \centering
    \includegraphics[width=\linewidth]{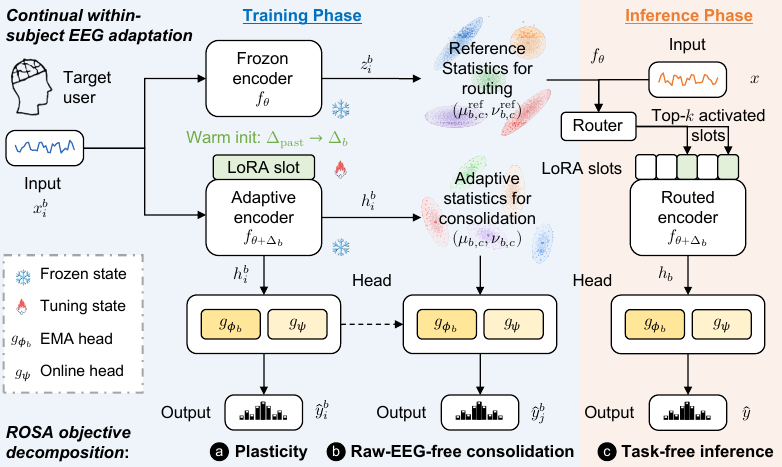}
    \caption{
    \textbf{Overall framework.}
    ROSA decomposes continual within-subject EEG adaptation into
    \subref{fig:framework-a} plastic block-wise adaptation,
    \subref{fig:framework-b} raw-EEG-free consolidation, and
    \subref{fig:framework-c} task-free inference. The frozen reference path stores
    routing statistics, while the adaptive LoRA path models temporal drift and
    stores compact statistics for head consolidation. At inference, reference
    statistics route each sample to the LoRA slots of relevant contexts for prediction.
    }
    \label{fig:framework}
    \phantomsubcaption\label{fig:framework-a}
    \phantomsubcaption\label{fig:framework-b}
    \phantomsubcaption\label{fig:framework-c}
\end{figure}

\subsection{Design Rationale and Overview}

\myPara{Challenges.}
Continual within-subject EEG adaptation must handle three coupled difficulties:
user-specific distributions keep drifting, raw EEG replay is undesirable due to
privacy and deployment constraints, and the relevant temporal context is unknown
at test time. The learner therefore needs to adapt to new regimes while
preserving accumulated knowledge and selecting which historical knowledge to
use.

\myPara{Core Insight.}
ROSA addresses this by decoupling context identification from adaptive
prediction. Frozen pretrained representations provide a stable space for
locating relevant temporal regimes, while lightweight context-specific adapters
model the evolving subject-specific distributions.

\myPara{Framework Overview.}
\cref{fig:framework} illustrates the overall framework of ROSA. Following the
rolling-origin protocol, ROSA processes chronological training blocks from a
fixed target subject. For block \(b\), let
\(
\mathcal{D}^{\mathrm{tr}}_b=\{(x_i^b,y_i^b)\}_{i=1}^{n_b}
\),
where \(b\) indexes the temporal block and \(i\) indexes samples within it.
ROSA proceeds in three steps. First, it adapts to the current block by
optimizing \(\mathcal{L}_{\mathrm{adapt}}\) (see \cref{eq:block_adapt}) with adaptive features
\(
h_i^b=f_{\theta+\Delta_b}(x_i^b)
\).
Second, it estimates compact adaptive-space statistics from
\(\{(h_i^b,y_i^b)\}_{i=1}^{n_b}\) and optimizes
\(\mathcal{L}_{\mathrm{con}}\) (see \cref{eq:consolidation}) for raw-EEG-free knowledge consolidation.
Third, it maintains a frozen reference path
\(
z_i^b=f_{\theta}(x_i^b)
\)
to store reference-space statistics for task-free routing, which selects
relevant LoRA slots during inference.

\subsection{Plasticity: Block-Wise Low-Rank Adaptation}
\label{sec:plasticity}

The first requirement is plasticity to new regimes. Since
different blocks from the same subject share the same label space but may have
different signal distributions, updating the whole pretrained backbone can
destabilize previously accumulated knowledge. ROSA therefore freezes the
pretrained encoder and assigns each block a lightweight low-rank adapter slot
\(\Delta_b\). During adaptation to block \(b\), only \(\Delta_b\) and the
shared output head \(g_{\psi}\) are updated, while previous adapters
\(\{\Delta_j\}_{j<b}\) and the backbone remain fixed.

\myPara{Causal Warm Start.}
A new adapter slot can be unstable when the current EEG block is limited or
noisy. Let \mbox{\(\Delta_b^P=A_b^P B_b^P\)} denote the LoRA update for projection
\(P\in\{K,V\}\). As a simple heuristic, for \(b>1\), ROSA initializes
\[
A_b^{P,(0)}=\frac{1}{b-1}\sum_{j<b}A_j^P,\qquad
B_b^{P,(0)}=\frac{1}{b-1}\sum_{j<b}B_j^P,
\]
using earlier blocks within the same rolling origin. For \(b=1\), \(A_1^P\)
uses Kaiming initialization and \(B_1^P=0\). Thus, ROSA averages the LoRA
factors separately rather than averaging the full updates \(\Delta_j^P\).
  
\myPara{Current-block objective.}
Using the adaptive features \(h_i^b\) defined above, ROSA optimizes the current
adapter and the shared output head with
\begin{equation}
\label{eq:block_adapt}
\mathcal{L}_{\mathrm{adapt}}
=
\frac{1}{n_b}
\sum_{i=1}^{n_b}
\mathrm{CE}
\left(
g_{\psi}(h_i^b)+m_{\mathcal{A}_b},
y_i^b
\right),
\end{equation}
where \(\mathcal{A}_b=\{y_i^b\}_{i=1}^{n_b}\) is the label set observed in
block \(b\). The mask \(m_{\mathcal{A}_b}\) sets logits of labels absent from
the current block to \(-\infty\), preventing locally unobserved classes from
being treated as forced negatives. The output head still retains the full
dataset-level label space.

\subsection{Stability: Raw-EEG-Free Statistic Consolidation}
\label{sec:stability}

The second requirement is stability under the raw-data constraint. In long-term
personalized EEG deployment, storing historical EEG segments is undesirable due
to privacy, storage, and deployment considerations. However, simply discarding
earlier blocks causes the shared output head to drift toward the most recent
temporal regime. ROSA therefore summarizes each adapted block with compact
class-conditioned statistics in the adaptive feature space.

\myPara{Adaptive-Space Statistics.}
After adapting block \(b\), ROSA freezes the current adapter slot and extracts
adaptive features \(h_i^b\) for all samples in the block. For each observed
class \(c\in\mathcal{A}_b\), where \(n_{b,c}=|\{i:y_i^b=c\}|\), ROSA stores
the class mean and diagonal variance:
\begin{equation}
\label{eq:adaptive_statistics}
\mu_{b,c}
=
\frac{1}{n_{b,c}}
\sum_{i:y_i^b=c} h_i^b,
~
\nu_{b,c}
=
\frac{1}{n_{b,c}}
\sum_{i:y_i^b=c}
\bigl(h_i^b-\mu_{b,c}\bigr)^{\odot 2}.
\end{equation}
Here, \((\cdot)^{\odot 2}\) denotes element-wise squaring, so
\(\nu_{b,c}\) stores only the diagonal variance. The retained memory contains
only \((\mu_{b,c},\nu_{b,c})\), rather than raw EEG samples.

\myPara{Statistic-Based Head Consolidation.}
To preserve knowledge accumulated from previous blocks, ROSA samples synthetic
adaptive features from the stored statistics:
\begin{equation}
\label{eq:pseudo_feature}
\tilde{h}_{b,c,k}
=
\mu_{b,c}
+
\xi_k\odot\sqrt{\nu_{b,c}},
\qquad
\xi_k\sim\mathcal{N}(0,I).
\end{equation}
Let \(\widetilde{\mathcal{D}}_{\le b}\) denote the pseudo-feature set sampled
from all stored statistics up to block \(b\), and let
\(\mathcal{Y}_{\le b}=\bigcup_{j\le b}\mathcal{A}_j\) be the causally observed
label set. ROSA consolidates only the shared output head by optimizing
\begin{equation}
\label{eq:consolidation}
\mathcal{L}_{\mathrm{con}}
=
\frac{1}{|\widetilde{\mathcal{D}}_{\le b}|}
\sum_{(\tilde{h},\tilde{y})\in\widetilde{\mathcal{D}}_{\le b}}
\mathrm{CE}
\left(
g_{\psi}(\tilde{h})+m_{\mathcal{Y}_{\le b}},
\tilde{y}
\right).
\end{equation}
During this stage, the pretrained encoder and all adapter slots remain frozen,
so historical knowledge is consolidated without replaying any raw EEG data.

\myPara{Temporal Head Ensemble.}
Consolidation pulls the online head toward all observed blocks, which can blur
the decision rule of an individual block. ROSA therefore keeps a
block-specific head snapshot \(g_{\phi_b}\) of the head before consolidation. Initialized from the online head \(\psi\),
\(\phi_b\) is updated after each adaptation step by
\begin{equation}
\label{eq:ema_head}
\phi_b
\leftarrow
\beta \phi_b+(1-\beta)\psi ,
\end{equation}
where \(\beta\) is the EMA weight. With \(\beta=0\), \(\phi_b\) is the head
at the end of block adaptation, so the EMA only smooths the snapshot.
During consolidation, only the online head \(g_{\psi}\) is updated, and the
snapshot \(g_{\phi_b}\) is kept for inference whenever block \(b\) is selected
by the router.

\subsection{Task-Free Inference:\\ Distribution-Guided Soft Routing}

\label{sec:router}

The final requirement is task-free inference without block identity. Since the
choice of adapter directly affects prediction reliability, ROSA routes each
test sample through class-conditioned distributions in a frozen reference
space, which remains stable throughout continual adaptation.

\myPara{Reference-Space Statistics.}
After adapting block \(b\), ROSA also extracts frozen reference features
\(z_i^b\) for routing. For each observed class \(c\in\mathcal{A}_b\), ROSA
stores class-conditioned reference statistics:
\begin{equation*}
\label{eq:reference_statistics}
\mu^{\rm ref}_{b,c}
=
\frac{1}{n_{b,c}}
\sum_{i:y_i^b=c} z_i^b,
~
\nu^{\rm ref}_{b,c}
=
\frac{1}{n_{b,c}}
\sum_{i:y_i^b=c}
\bigl(z_i^b-\mu^{\rm ref}_{b,c}\bigr)^{\odot 2}.
\end{equation*}
The reference memory
is
\(\mathcal{R}_b=\{(\mu^{\rm ref}_{b,c},\nu^{\rm ref}_{b,c},n_{b,c})\}_{c\in\mathcal{A}_b}\),
which is used only for routing.

\myPara{Class-Conditioned Context Scoring.}
Given a test sample \(x\), the frozen reference encoder produces
\(z(x)=f_{\theta}(x)\). ROSA scores each adapted block by aggregating
class-conditioned reference likelihoods:
\begin{equation}
\label{eq:routing_score}
s_b(x)
=
\log
\frac{1}{|\mathcal{A}_b|}
\sum_{c\in\mathcal{A}_b}
\exp(\ell_{b,c}(x)),
\end{equation}
where \(\ell_{b,c}(x)\) is the diagonal Gaussian log-likelihood of \(z(x)\)
under the reference statistics \((\mu^{\rm ref}_{b,c},\nu^{\rm ref}_{b,c})\),
with variances floored at \(\varepsilon_r=10^{-4}\).
The score \(s_b(x)\) measures how well the test sample matches the
class-conditioned reference distribution of block \(b\) over its observed
classes.

\myPara{Top-\(k\) Soft Routing.}
Let \(\mathcal{T}_{\mathrm{adapt}}\) be the current adapted context set.
ROSA first standardizes the candidate scores within this set:
\[
  \bar{s}_b(x)
  =
  \frac{
    s_b(x)-\mathrm{mean}_{j\in\mathcal{T}_{\mathrm{adapt}}}s_j(x)
  }{
    \max\bigl(\mathrm{std}_{j\in\mathcal{T}_{\mathrm{adapt}}}s_j(x),\varepsilon_s\bigr)
  }.
\]
It then applies a top-\(k\) mask to the standardized scores and computes
routing weights as
\begin{equation}
\label{eq:topk_routing}
\alpha_b(x)
=
\operatorname{softmax}_{b\in\mathcal{T}_{\mathrm{adapt}}}
\left(
\frac{\sqrt{B}}{2}
\operatorname{TopK}\!\left(\bar{s}_b(x)\right)
\right),
\end{equation}
where \(\operatorname{TopK}(\cdot)\) keeps the selected top-\(k\) context
scores and sets all non-selected scores to \(-\infty\). Thus, non-selected
contexts receive zero routing weight, and \(k=0\) bypasses routing and uses
the latest causally available slot. This top-\(k\) routing balances two
extremes: hard single-context routing may be brittle for ambiguous EEG samples,
whereas averaging over all historical contexts may introduce irrelevant
adapters under temporal drift. 
The factor \(\sqrt{B}/2\) is used as a fixed protocol-dependent score scaling,
avoiding an additional tuned temperature hyperparameter. We examine routing
sensitivity in the experiments (see \cref{fig:k}).

\myPara{Routed Prediction.}
For each selected block \(b\in\mathcal{K}_k(x)\), ROSA activates the
corresponding adapter and computes \(h_b(x)=f_{\theta+\Delta_b}(x)\). The
temporal head ensemble fuses the consolidated online head \(g_{\psi}\), which
provides global decision boundaries, and the block-specific snapshot
\(g_{\phi_b}\), which preserves the routed temporal regime, by an element-wise
maximum of their softmax probabilities,
\(r_{b,c}(x)=\max(p^{\mathrm{on}}_{b,c}(x),p^{\mathrm{ema}}_{b,c}(x))\)
for every label \(c\) in the dataset-level label space:
\begin{equation}
\label{eq:final_prediction}
q_c(x)
=
\sum_{b\in\mathcal{K}_k(x)}
\alpha_b(x) r_{b,c}(x),
\end{equation}
and predicts \(\hat{y}=\arg\max_c q_c(x)\).
Overall, ROSA performs task-free inference by first identifying relevant
temporal regimes in a stable reference space, and then predicting with the
corresponding adapters and head ensemble.

\section{Experiments}
\footnotetext[2]{Due to page limit, more implementation constants, computational comparisons, and subject-wise results are reported in the appendix. ROSA adapts over blocks without storing raw EEG.}

\begin{table*}[t]
\centering
\caption{
\textbf{Overall performance} under the rolling-origin protocol with whole-block adaptation and future-block evaluation. 
Results are mean \(\pm\) standard deviation over subject-seed runs. Each run first averages over valid rolling-origin windows for one subject and one seed. Bold marks the best causal continual method, with the offline Joint reference excluded.
}
\renewcommand\arraystretch{1.12}
\setlength{\tabcolsep}{6pt}
\resizebox{\textwidth}{!}{%
\begin{tabular}{lccccccccc}
\toprule
\multirow{2.5}{*}{\bf Method}
  & \multicolumn{3}{c}{\bf BCI2a}
  & \multicolumn{3}{c}{\bf ISRUC}
  & \multicolumn{3}{c}{\bf HMC} \\
  \cmidrule(lr){2-4}
  \cmidrule(lr){5-7}
  \cmidrule(lr){8-10}
  & tb6 & tb8 & tb10
  & tb6 & tb8 & tb10
  & tb6 & tb8 & tb10 \\
\midrule
Joint
  & \res{0.427}{0.070} & \res{0.412}{0.069} & \res{0.412}{0.068}
  & \res{0.656}{0.064} & \res{0.657}{0.061} & \res{0.642}{0.065}
  & \res{0.594}{0.059} & \res{0.586}{0.066} & \res{0.597}{0.066} \\
\midrule
EWC
  & \res{0.376}{0.046} & \res{0.358}{0.051} & \res{0.362}{0.056}
  & \res{0.583}{0.076} & \res{0.566}{0.094} & \res{0.524}{0.097}
  & \res{0.535}{0.090} & \res{0.511}{0.071} & \res{0.505}{0.077} \\
LwF
  & \res{0.368}{0.057} & \res{0.363}{0.052} & \res{0.360}{0.048}
  & \res{0.487}{0.106} & \res{0.439}{0.098} & \res{0.421}{0.100}
  & \res{0.458}{0.078} & \res{0.418}{0.076} & \res{0.404}{0.064} \\
Head-Only
  & \res{0.377}{0.051} & \res{0.356}{0.046} & \res{0.366}{0.049}
  & \res{0.587}{0.080} & \res{0.535}{0.087} & \res{0.479}{0.107}
  & \res{0.530}{0.094} & \res{0.504}{0.077} & \res{0.461}{0.085} \\
O-LoRA
  & \res{0.373}{0.051} & \res{0.360}{0.053} & \res{0.360}{0.054}
  & \res{0.565}{0.084} & \res{0.539}{0.084} & \res{0.462}{0.109}
  & \res{0.537}{0.093} & \res{0.496}{0.078} & \res{0.466}{0.078} \\
InfLoRA
  & \res{0.372}{0.043} & \res{0.354}{0.044} & \res{0.367}{0.056}
  & \res{0.571}{0.087} & \res{0.544}{0.085} & \res{0.481}{0.110}
  & \res{0.541}{0.083} & \res{0.505}{0.072} & \res{0.487}{0.075} \\
LoRA-Sub
  & \res{0.373}{0.050} & \res{0.351}{0.052} & \res{0.366}{0.050}
  & \res{0.565}{0.085} & \res{0.518}{0.089} & \res{0.473}{0.113}
  & \res{0.542}{0.095} & \res{0.508}{0.077} & \res{0.481}{0.081} \\
SeqLoRA
  & \res{0.376}{0.045} & \res{0.360}{0.053} & \res{0.363}{0.059}
  & \res{0.582}{0.082} & \res{0.533}{0.079} & \res{0.466}{0.105}
  & \res{0.528}{0.089} & \res{0.495}{0.079} & \res{0.469}{0.072} \\
SD-LoRA
  & \res{0.363}{0.038} & \res{0.358}{0.047} & \res{0.349}{0.049}
  & \res{0.487}{0.088} & \res{0.420}{0.099} & \res{0.369}{0.083}
  & \res{0.447}{0.095} & \res{0.427}{0.081} & \res{0.406}{0.070} \\
KeepLoRA
  & \res{0.374}{0.046} & \res{0.359}{0.051} & \res{0.369}{0.051}
  & \res{0.589}{0.086} & \res{0.547}{0.082} & \res{0.483}{0.114}
  & \res{0.542}{0.100} & \res{0.520}{0.073} & \res{0.507}{0.083} \\
HiDe-LoRA
  & \res{0.369}{0.047} & \res{0.359}{0.048} & \res{0.360}{0.047}
  & \res{0.470}{0.096} & \res{0.464}{0.093} & \res{0.419}{0.098}
  & \res{0.463}{0.095} & \res{0.446}{0.070} & \res{0.442}{0.064} \\
RanPAC
  & \res{0.342}{0.067} & \res{0.347}{0.061} & \res{0.344}{0.062}
  & \res{0.586}{0.151} & \res{0.573}{0.098} & \res{0.562}{0.113}
  & \res{0.577}{0.085} & \res{0.520}{0.079} & \res{0.531}{0.114} \\
\rowcolor{gray!10}
\textbf{ROSA (Ours)}
  & \bestres{0.399}{0.055} & \bestres{0.386}{0.056} & \bestres{0.387}{0.065}
  & \bestres{0.621}{0.079} & \bestres{0.596}{0.109} & \bestres{0.577}{0.112}
  & \bestres{0.587}{0.079} & \bestres{0.578}{0.080} & \bestres{0.563}{0.081} \\
\bottomrule
\end{tabular}%
}
\vspace{-0.25cm}
\label{tab:main_results}
\end{table*}

\subsection{Experimental Setups}

\myPara{Benchmarks.}
We evaluate ROSA on
BCI2a~\cite{brunner2008bci2a,tangermann2012bci},
ISRUC~\cite{khalighi2016isruc}, and
HMC~\cite{alvarezestevez2022hmc,alvarezestevez2021interdatabase,
goldberger2000physionet}:
BCI2a is a four-class motor
imagery benchmark with all nine subjects, while ISRUC and HMC are five-class
sleep-staging benchmarks evaluated on fixed ten-subject subsets. These
subsets are selected by data-only screening before
evaluation; subject identities and screening criteria are given in Appendix~\ref{app:benchmark}.

For each subject, EEG segments are sorted chronologically and partitioned into
$\mathrm{tb}\in\{6,8,10\}$ contiguous blocks. We use a rolling-origin protocol
with one warm-up block, one future block, stride one, and history length equal
to half of the partition, yielding histories of $3$, $4$, and $5$ blocks for
tb6, tb8, and tb10. At each origin, the model adapts to the warm-up/history
prefix and is evaluated on the next chronological future block; the origin is
then shifted to obtain multiple history-to-future runs without breaking
temporal order.

\myPara{Evaluation Metrics.}
We use \emph{Future BAcc} as the primary metric. For each rolling origin, it is computed as seen-conditioned balanced accuracy on the complete future block: scoring retains only samples whose ground-truth labels have appeared in the corresponding warm-up/history prefix, and balanced accuracy averages recall over the classes present in this filtered set. This filtering is an evaluation choice rather than an output-space restriction; all methods produce logits over the full set of dataset labels. \cref{tab:appendix_seen_coverage} shows that retained-sample coverage is nearly complete, with no excluded samples on BCI2a/HMC and only 0.68--2.87\% on ISRUC. Without filtering, ROSA still leads on ISRUC (\cref{tab:appendix_unfiltered}). We use five seeds, giving 45, 50, and 50 subject--seed runs on BCI2a, ISRUC, and HMC. We first average Future BAcc equally over all valid rolling origins of each run, then report the mean and standard deviation across runs.


\myPara{Implementation Details.}
We adopt the ReVE EEG foundation model~\cite{elouahidi2025reve} with its
corresponding ReVE position bank as the pretrained backbone. All methods, including the offline Joint reference, use a batch size of 64.
Optimization uses AdamW with
weight decay $0.01$; for common baseline settings, the head learning rate is
$10^{-3}$ and the backbone learning rate is $10^{-5}$. ROSA uses flattened
ReVE features and context-specific LoRA slots with rank $r=8$, scale $16$,
and dropout $0.1$. LoRA modules are injected into the fused
\textbf{to\_qkv} attention projection, with low-rank updates applied only to
the key and value components. 
More implementation constants and ablation variant definitions are reported in
\cref{tab:appendix_configuration,tab:appendix_component_ablation}.


\subsection{Experimental Results and Analysis}

\myPara{Baselines.}
We compare ROSA against diverse raw-EEG-free CL baselines:
(1) simple adaptation and reference baselines, including Head-Only,
sequential LoRA fine-tuning (SeqLoRA)~\cite{hu2022lora}, and offline Joint;
(2) classical regularization-based methods EWC~\cite{kirkpatrick2017overcoming}
and LwF~\cite{li2017learning}; (3) PEFT-based CL methods, including
O-LoRA~\cite{wang2023olora}, InfLoRA~\cite{liang2024inflora},
LoRA-Sub~\cite{liu2025lorasub}, SD-LoRA~\cite{wu2025sdlora},
KeepLoRA~\cite{luo2026keeplora}, and HiDe-LoRA based on
HiDe~\cite{wang2023hide}; and (4) the analytic classifier baseline
RanPAC~\cite{mcdonnell2023ranpac}. To fit the raw-EEG-free setting,
HiDe-LoRA is adapted by replacing its replay-dependent memory with
block--class diagonal Gaussian statistics and sampled pseudo-features for
routing, while keeping its task-specific adapter mechanism unchanged. Joint
trains on the pooled warm-up and history data within each rolling window and
is reported only as an offline reference.

\myPara{Overall Performance.}
\cref{tab:main_results} reports the main rolling-origin results. ROSA
achieves the best causal continual-learning performance in all nine
dataset--granularity settings, with an average score of $0.5215$ compared
with $0.4956$ for the strongest non-Joint causal baseline in each setting.
The average gain is therefore $+0.0259$, achieved with half of the baseline
training epochs (10 versus 20). The offline Joint reference ($0.5536$)
retrains on all raw warm-up/history EEG of the window at every update. Without
storing any raw EEG, ROSA closes 45\% of the gap between the strongest causal
baseline and this reference. The gains are especially pronounced on ISRUC and HMC,
where temporal drift and local class imbalance make raw-EEG-free adaptation
particularly challenging for causal methods.

\myPara{Key Observations.}
Three patterns stand out in \cref{tab:main_results}. First, the strongest
baseline changes across settings, whereas ROSA ranks first in all nine. Second,
most baselines degrade sharply as blocks become shorter. From tb6 to tb10 on
ISRUC, SeqLoRA falls from $0.582$ to $0.466$ and Head-Only from $0.587$ to
$0.479$, while ROSA only moves from $0.621$ to $0.577$, so it keeps its lead as
drift becomes more frequent. Its largest margin, $+5.8$ pp, occurs on HMC tb8, where every baseline stays at or below $0.520$.
Third, LoRA-based CL methods designed for task-incremental shifts, such as
O-LoRA, InfLoRA, and SD-LoRA, stay within 0.6 pp of SeqLoRA or fall below it.
Isolating parameter subspaces alone thus does not handle within-subject drift
under a label space shared by all temporal blocks.

\myPara{Subject-Level Evidence.}
Against the strongest causal baseline of each setting, ROSA wins on 8/9,
6/10, and 7/10 subjects on BCI2a, ISRUC, and HMC, using five-seed subject
means. The pooled bootstrap 95\% confidence interval of the gain,
$[+0.76,+3.13]$ pp, excludes zero, and a paired Wilcoxon test confirms the
improvement on BCI2a (Holm-adjusted $p=0.035$). ROSA also has the lowest
forgetting, $0.034$ versus $0.047$--$0.157$ for the baselines
(\cref{tab:appendix_additional_metrics}).

\myPara{Comparison Beyond CL Baselines.}
Appendix~\ref{app:extra} compares ROSA with non-CL alternatives. On ISRUC,
classic within-subject EEG adaptation, including causal Euclidean
alignment~\cite{he2020transfer}, adaptive channel normalization, and
recent-block recalibration, reaches at most $0.5598$, compared with $0.5979$
for ROSA. Raw-sample experience replay must keep 25\% of the raw history to
match ROSA, which stores no raw EEG. An S-Prompts-style domain-incremental
baseline~\cite{wang2022sprompts} with per-block LoRA and K-means prototype
selection obtains $0.4510$ over the nine settings, compared with $0.5215$.

\newcommand{\cmark}{\ding{51}}
\newcommand{\xmark}{\ding{55}}

\begin{table}[t]
\centering
\caption{
\textbf{Average ablation results} over tb6, tb8, and tb10.
Superscripts denote the relative drop from Full ROSA.
}
\label{tab:ablation_dataset_mean}
\setlength{\tabcolsep}{2pt}
\resizebox{\linewidth}{!}{%
\begin{tabular}{lccccllll}
\toprule
\multirow{2.5}{*}{\bf Setting}
& \multicolumn{4}{c}{\bf Module} 
& \multicolumn{4}{c}{\bf Performance} \\
\cmidrule(lr){2-5} \cmidrule(lr){6-9}
& Warm & Router & Ens. & Con.
& BCI2a & ISRUC & HMC & Overall \\
\midrule
Full ROSA
& \cmark & \cmark & \cmark & \cmark
& \textbf{0.3906}
& \textbf{0.5979}
& \textbf{0.5760}
& \textbf{0.5215} \\

\midrule
\multicolumn{9}{l}{\textit{Single-module removal}} \\
w/o Warm Start
& \xmark & \cmark & \cmark & \cmark
& 0.3904\drop{0.05}
& 0.5963\drop{0.27}
& 0.5644\drop{2.01}
& 0.5170\drop{0.86} \\
w/o Router
& \cmark & \xmark & \cmark & \cmark
& 0.3852\drop{1.38}
& 0.5931\drop{0.80}
& 0.5628\drop{2.29}
& 0.5137\drop{1.50} \\
w/o Head Ensemble
& \cmark & \cmark & \xmark & \cmark
& 0.3817\drop{2.28}
& 0.5664\drop{5.27}
& 0.5555\drop{3.56}
& 0.5012\drop{3.89} \\
w/o Consolidation
& \cmark & \cmark & \cmark & \xmark
& 0.3836\drop{1.79}
& 0.5798\drop{3.03}
& 0.5479\drop{4.88}
& 0.5038\drop{3.39} \\

\midrule
\multicolumn{9}{l}{\textit{Module interaction removal}} \\ 
w/o Router + Head Ensemble
& \cmark & \xmark & \xmark & \cmark
& 0.3785\drop{3.11}
& 0.5660\drop{5.33}
& 0.5491\drop{4.67}
& 0.4979\drop{4.53} \\
w/o Router + Consolidation
& \cmark & \xmark & \cmark & \xmark
& 0.3774\drop{3.40}
& 0.5638\drop{5.70}
& 0.5236\drop{9.11}
& 0.4883\drop{6.37} \\
w/o Head Ensemble + Con.
& \cmark & \cmark & \xmark & \xmark
& 0.3745\drop{4.14}
& 0.5440\drop{9.02}
& 0.5208\drop{9.59}
& 0.4797\drop{8.02} \\
\bottomrule
\end{tabular}
}
\end{table}

\myPara{Ablation Study.}
\cref{tab:ablation_dataset_mean} shows that all components contribute to ROSA.
Removing the temporal head ensemble gives the largest overall drop of 3.89\%,
highlighting the importance of combining the consolidated online head with
context-specific EMA snapshots. Removing raw-EEG-free consolidation also causes
a clear drop of 3.39\%, especially on HMC, confirming the need to retain
historical subject-specific knowledge without raw EEG replay. The router
consistently improves performance by selecting relevant temporal contexts,
while warm start provides a smaller but positive gain by stabilizing new
adapter initialization. The interaction rows further show that
jointly removing key modules, especially the router with consolidation or the
head ensemble with consolidation, leads to larger degradation.

\myPara{Role of the Router.}
The router retrieves the block-specific snapshots without block identity. With
the head ensemble active, it contributes $1.55$ pp (w/o Consolidation versus
w/o Router + Consolidation in \cref{tab:ablation_dataset_mean}), and on ISRUC
it identifies the source block of history samples with 94.82\% top-1 accuracy
(Appendix~\ref{app:extra}). Multiple slots alone are not sufficient.
HiDe-LoRA uses the same number of trainable parameters, per-block adapters, and
Gaussian statistics for routing, yet reaches only $0.4212$ compared with
$0.5215$ (\cref{tab:computational_comparison}). ROSA's persistent memory
of 186--239 MB is close to 176--233 MB for HiDe-LoRA and InfLoRA.

\begin{figure}[t]
    \centering
    \includegraphics[width=1\linewidth]{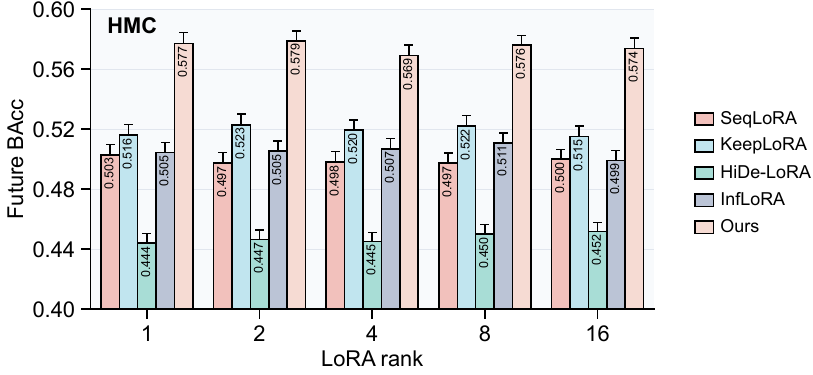}
    \caption{
     \textbf{LoRA-rank sensitivity} on HMC. ROSA remains robust across rank values. Full results for all datasets are in \cref{tab:appendix_lora_rank}.
    }
    \label{fig:lora-rank-impact}
\end{figure}

\myPara{Impact of LoRA Ranks.}
\cref{fig:lora-rank-impact} shows the LoRA-rank sensitivity on HMC, with complete results for all datasets reported in \cref{tab:appendix_lora_rank}. ROSA remains competitive across rank values, indicating that its advantage is robust to adapter capacity rather than relying on a carefully selected rank. We use \(r=8\) by default, which provides sufficient adaptation capacity while avoiding unnecessary trainable parameters.
\begin{figure}[t]
    \centering
    \begin{overpic}[width=0.49\linewidth]{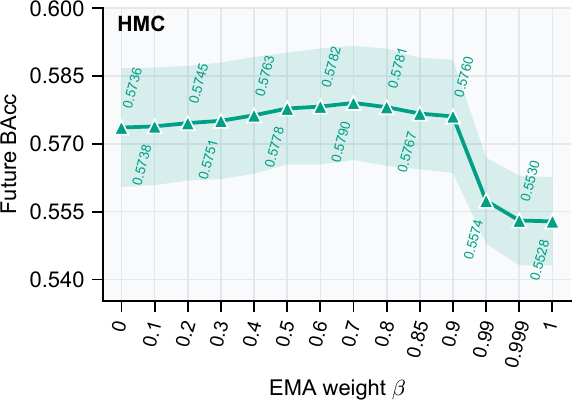}
    \put(0,1){\tiny\sf\textbf{(a)}}
    \end{overpic}
    \begin{overpic}[width=0.49\linewidth]{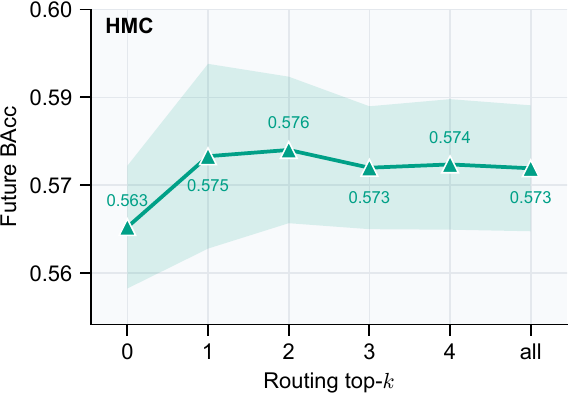}
    \put(0,1){\tiny\sf\textbf{(b)}}
    \end{overpic}
    \caption{
    \textbf{Hyperparameter sensitivity} on HMC. ROSA remains stable across a broad range
    of moderate EMA weights \subref{fig:ema-alpha} and a wide range of \(k>0\) \subref{fig:k}. Complete per-setting results for
    BCI2a and ISRUC are provided in \cref{tab:appendix_ema_tb,tab:appendix_topk_tb}.
    }
    \label{fig:ema-topk-sensitivity}
    \phantomsubcaption\label{fig:ema-alpha}
    \phantomsubcaption\label{fig:k}
\end{figure}

\myPara{Impact of EMA Weight $\beta$.}
Fig.~\ref{fig:ema-alpha} evaluates the EMA weight $\beta$ on HMC over the range $[0,1]$; the corresponding sweeps for BCI2a and ISRUC are reported in \cref{tab:appendix_ema_tb}. Across all three datasets, ROSA maintains stable performance over a broad range of moderate EMA weights, showing that the method is not sensitive to the exact choice of this hyperparameter; on HMC, performance peaks at $\beta=0.7$, with differences remaining small for $\beta \leq 0.9$. In contrast, very large values such as $\beta=0.99$ lead to noticeable degradation, suggesting that overly slow EMA updates may prevent the temporal head from adapting to new contexts. We therefore set $\beta=0.9$ by default, retaining sufficient temporal smoothing while preserving adaptivity.

\myPara{Impact of Routing Top-\(k\).}
\cref{fig:k} evaluates the routing top-\(k\) value on HMC, with
dataset-level sweeps reported in \cref{tab:appendix_topk_tb}. Compared with no
routing (\(k=0\)), positive \(k\) values improve or maintain
performance, confirming the benefit of selecting relevant contexts.
We use \(k=2\) by default to reduce single-context routing errors while avoiding
unnecessary aggregation over all historical contexts.

\begin{figure}[t]
    \centering
    \includegraphics[width=0.9\linewidth]{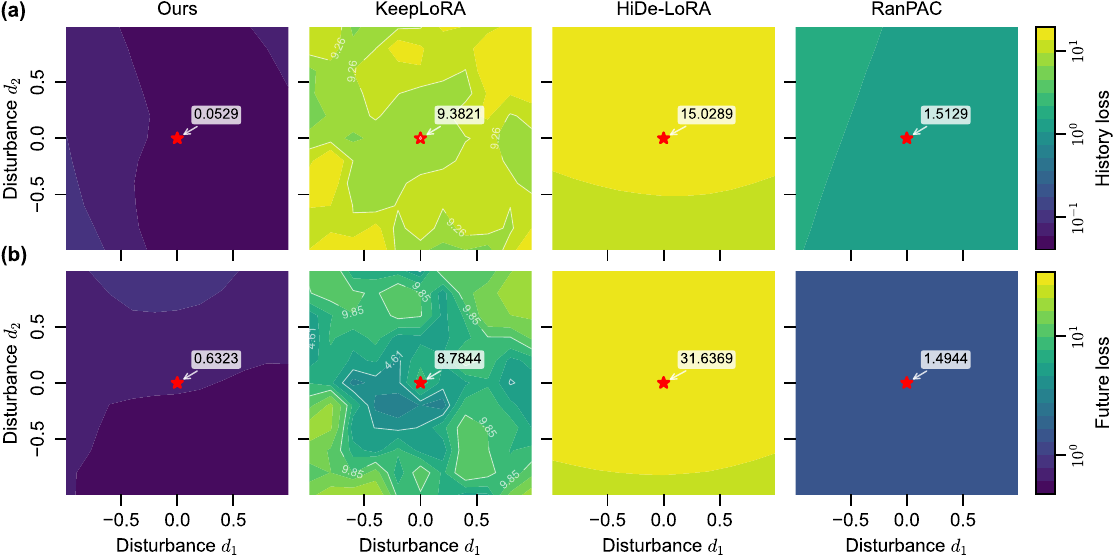}
    \caption{
    \textbf{Loss landscape comparison} on HMC tb10. ROSA reaches a lower optimum with flatter contours than the baselines.
    }
    \label{fig:landscape}
\end{figure}


\myPara{Loss Landscape Analysis.}
Fig.~\ref{fig:landscape} compares the HMC history and future loss landscapes
around the learned solutions. The landscapes are generated by applying
perturbations along two random directions and averaging over 10 runs. ROSA
attains the lowest history and future losses (0.0529 and 0.6323), whereas
KeepLoRA, HiDe-LoRA, and RanPAC reach at least 1.5129 and 1.4944. ROSA also yields 2--6$\times$ smaller
Hessian traces than these baselines on both losses (\cref{tab:hessian}),
indicating a lower and flatter local optimum around the learned solution of ROSA.

\begin{figure}
    \centering
    \includegraphics[width=\linewidth]{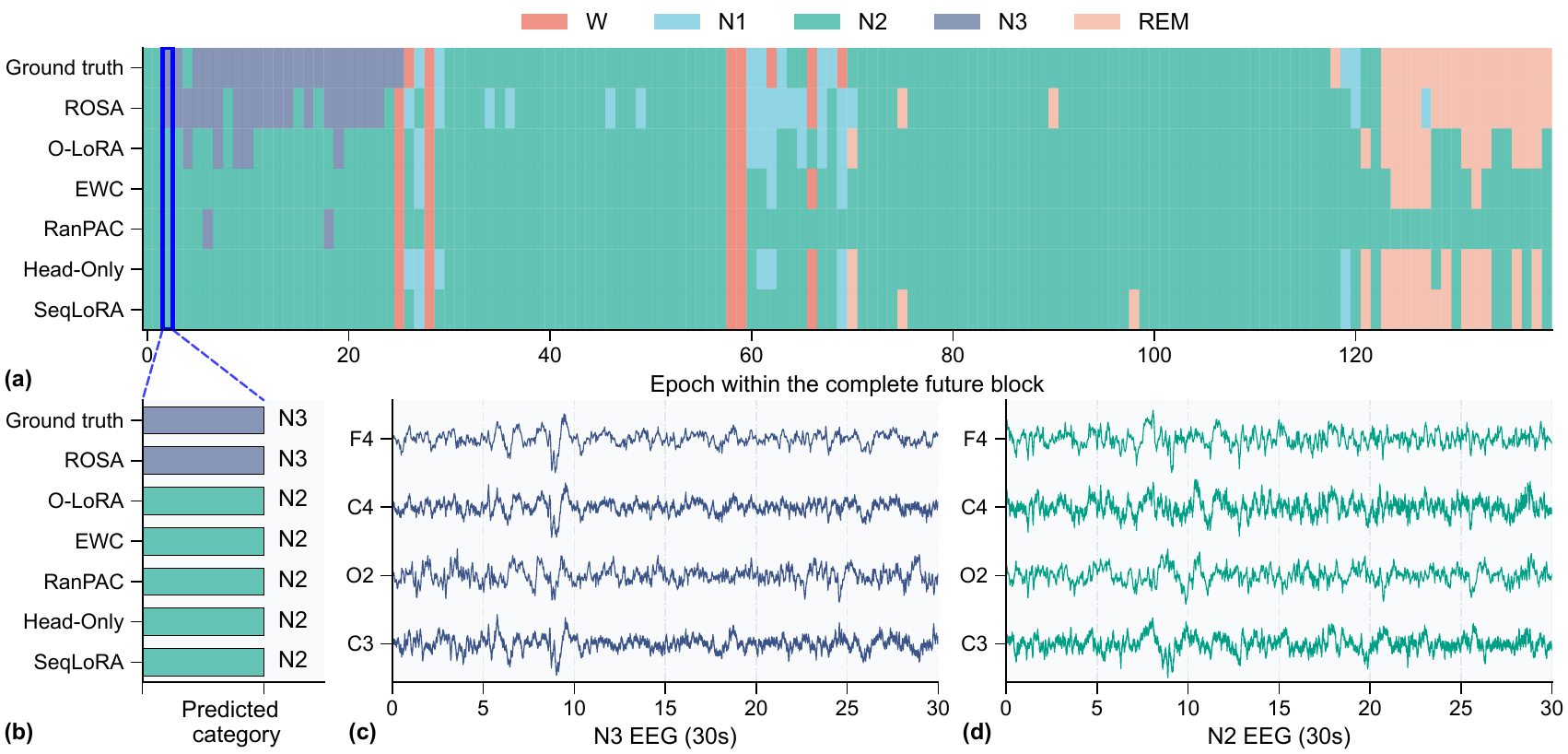}
    \caption{
    \textbf{Case study on future-block sleep-stage prediction.}
    \subref{fig:case_study-a} Prediction trajectories over a complete future block. ROSA better follows
    the ground-truth transitions than the compared baselines. \subref{fig:case_study-b} In a zoomed-in
    ambiguous epoch, ROSA correctly predicts N3, while other methods predict N2.
    \subref{fig:case_study-c}--\subref{fig:case_study-d} Representative N3 and N2 EEG traces show the subtle signal
    differences behind this decision.
    }
    \label{fig:case_study}
    \phantomsubcaption\label{fig:case_study-a}
    \phantomsubcaption\label{fig:case_study-b}
    \phantomsubcaption\label{fig:case_study-c}
    \phantomsubcaption\label{fig:case_study-d}
\end{figure}

\myPara{Case Study.}
\cref{fig:case_study} presents a representative future-block sleep-staging example.
Several baselines tend to over-predict the dominant N2 stage and fail to recover
local stage transitions. In contrast, ROSA produces a prediction trajectory that
better follows the ground truth. The zoomed-in epoch (see \cref{fig:case_study-b}) further shows that ROSA
correctly identifies an N3 segment, whereas O-LoRA, EWC, RanPAC, Head-Only, and
SeqLoRA misclassify it as N2. 
This case suggests that ROSA better captures the subtle N2/N3 stage cues under future subject-specific drift.

\section{Conclusion}
We studied continual within-subject EEG adaptation, where an EEG foundation
model must adapt to chronologically evolving signals from the same user. Our
rolling-origin benchmark preserves causal temporal structure and shows that
temporally mixed evaluation overestimates adaptation performance. ROSA
combines block-wise low-rank adaptation, raw-EEG-free statistical
consolidation, and distribution-guided routing, and outperforms representative
causal baselines in all nine settings without storing raw EEG, with the lowest
forgetting among causal methods. These results
highlight user-specific adaptation as a key evaluation criterion for future EEG
foundation models.

\myPara{Limitations and Future Work}
ROSA assumes that the labels of a block become available after the block, for
example from cued calibration runs or scored polysomnography. Formal privacy
protection for the stored statistics, open-set labels, and other EEG
foundation models remain open.

\clearpage

\section*{Impact Statement}
This work helps EEG foundation models adapt to individual users, with potential
benefits for brain-computer interfaces and sleep monitoring. Since EEG is
sensitive personal data, ROSA stores no raw EEG, and all
experiments use public datasets. Clinical use would require further validation.

\section*{AI Use Statement}
Large language models were used to assist with editing the manuscript, drafting
parts of the appendix text from results produced by the authors, and LaTeX
formatting. The research ideas, method, experiments, and results are the work
of the authors, who checked all text and take full responsibility for the
content of the paper.

\bibliography{icml2027}

\clearpage
\appendix
\setcounter{figure}{0}
\setcounter{table}{0}
\setcounter{equation}{0}
\setcounter{algorithm}{0}
\renewcommand{\thefigure}{S\arabic{figure}}
\renewcommand{\thetable}{S\arabic{table}}
\renewcommand{\theequation}{S\arabic{equation}}
\renewcommand{\thealgorithm}{S\arabic{algorithm}}
\renewcommand{\theHfigure}{S\arabic{figure}}
\renewcommand{\theHtable}{S\arabic{table}}
\renewcommand{\theHequation}{S\arabic{equation}}
\renewcommand{\theHalgorithm}{S\arabic{algorithm}}

\onecolumn
\raggedbottom
\makeatletter
\renewenvironment{table}[1][]{\@float{table}[H]}{\float@endH}
\renewenvironment{table*}[1][]{\@float{table}[H]}{\float@endH}
\renewenvironment{figure}[1][]{\@float{figure}[H]}{\float@endH}
\makeatother
\begin{center}
{\bfseries\LARGE Appendix}
\end{center}
\vspace{0.3cm}

\makeatletter
\def\addcontentsline#1#2#3{\addtocontents{#1}{\protect\contentsline{#2}{#3}{\thepage}{\@currentHref}\protected@file@percent}}
\makeatother
\tableofcontents

\myPara{Overview.}
This appendix gives the details needed to reproduce the benchmark and further
evidence for the claims of the main paper. Appendix~\ref{app:benchmark}
specifies the data screening, the rolling-origin construction, and the scoring
rule. Appendix~\ref{app:impl} reports the configuration, the baseline
adaptations, and the computational cost, and Appendix~\ref{app:alg} gives the
pseudocode of ROSA. Appendix~\ref{app:metrics} adds standard continual-learning
metrics. Appendix~\ref{app:extra} tests the main results from further angles,
including non-CL alternatives, routing accuracy, adaptation without resets,
latency, and privacy. Appendices~\ref{app:component}--\ref{app:landscape}
expand the component, hyperparameter, and loss-landscape analyses of the main
paper.

\section{Benchmark and Evaluation Details}
\label{app:benchmark}

\subsection{Dataset Inclusion Policy}

\myPara{Why Screening Is Needed.}
Rolling-origin evaluation splits each subject into up to ten chronological
blocks, and every block must contain enough samples per class to estimate
class statistics and to score balanced accuracy. Short sleep recordings, or
recordings in which a stage is missing or nearly empty, would yield origins
whose prefix lacks a class or whose future block is dominated by a single
stage, which would make balanced accuracy unstable across origins.

\myPara{Procedure.}
\cref{tab:appendix_subject_selection} lists the subject identities and the
screening rules. The screening was completed before the final method
comparison and used only recording length and global label statistics. No
prediction of Joint, ROSA, or any baseline entered the selection, so the
subsets cannot favor a particular method. BCI2a requires no filtering because
all nine subjects have identical trial counts and balanced labels. For ISRUC
and HMC, the rules retain sufficiently long recordings with complete five-stage
coverage and non-negligible minority stages, and fix ten subjects per dataset. Together with the rolling-origin construction below, these rules fully
specify the benchmark of \cref{sec:benchmark} on public recordings, which
supports its use as a reproducible protocol for future work on continual within-subject EEG adaptation.

\begin{table*}[!htbp]
\centering
\caption{Dataset inclusion policy. Subject screening was completed before the final method comparison and used recording length and label statistics only; no Joint, ROSA, or baseline prediction entered the selection rules.}
\label{tab:appendix_subject_selection}
\setlength{\tabcolsep}{5pt}
\begin{tabular}{lp{0.23\textwidth}p{0.49\textwidth}}
\toprule
\bf Dataset & \bf Included subjects & \bf Data-only inclusion rule \\
\midrule
BCI2a & A01--A09 (all 9 subjects) & All subjects are retained: each has 576 trials with 144 trials in each of four motor-imagery classes. \\
ISRUC & sub10, sub17, sub20, sub25, sub31, sub56, sub64, sub72, sub88, sub90 & At least 990 ordered 30-s epochs (8.25 h) and complete five-stage coverage; sub87 is excluded as a global imbalance outlier with only 8 minority-stage epochs. \\
HMC & sub41, sub62, sub78, sub82, sub96, sub110, sub120, sub136, sub137, sub140 & Complete five-stage coverage, at least 1050 ordered 30-s epochs (8.75 h), and at least 35 epochs in the subject's minority stage; the final set is the length-first 10-subject subset satisfying these criteria. \\
\bottomrule
\end{tabular}
\end{table*}

\subsection{Rolling-Origin Construction}

Each subject is processed independently. After chronological sorting, its EEG
stream is divided into \(B\in\{6,8,10\}\) contiguous blocks. Every rolling
origin contains one warm-up block, \(B/2\) history blocks, and the immediately
following future block. The origin advances by one block, producing two, three,
and four origins per subject for tb6, tb8, and tb10, respectively. Model,
optimizer, and method-specific states are reinitialized at the start of every
origin. Adaptation consumes each warm-up/history block in its entirety, and the
complete future block remains held out for evaluation.

\myPara{Example.}
For tb8, the first origin uses block 1 as warm-up, blocks 2--5 as history, and
block 6 as the future block. The next two origins shift this window to blocks
2--7 and 3--8. With nine BCI2a subjects and ten per sleep dataset,
this yields 18, 27, and 36 origins on BCI2a and 20, 30, and 40 on each
sleep dataset for tb6, tb8, and tb10 (\cref{tab:appendix_seen_coverage}).

\myPara{Why Reset at Each Origin.}
As in rolling-origin evaluation of forecasting models, each origin is an
independent causal backtest. Every origin starts from the same pretrained
model and adapts over a prefix of four to six blocks, and averaging over
origins covers the complete timeline of each subject. Appendix~\ref{app:noreset}
complements this protocol with a single run over the full timeline of each
subject, without resetting the model between origins.

\subsection{Seen-Conditioned Evaluation Coverage}

\myPara{Why Condition on Seen Labels.}
A class that never occurs in the causal prefix cannot be learned by any causal
method. Its future samples therefore measure label availability rather than
adaptation, and they lower all causal methods alike.

\myPara{Definition and Coverage.}
For one origin, let \(\mathcal{Y}_{\mathrm{prefix}}\) be the labels observed in
its causal warm-up/history prefix. Future BAcc retains future samples with
ground-truth labels in \(\mathcal{Y}_{\mathrm{prefix}}\), and then averages
recall across the classes present in this retained set. This changes scoring
only: every method still predicts over the complete dataset label space.
\cref{tab:appendix_seen_coverage} quantifies the resulting coverage. No evaluated
origin is invalid or contains only one scored class. BCI2a and HMC retain every
future sample. The only exclusions occur in ISRUC and account for \(0.68\%\) to
\(2.87\%\) of future samples, depending on temporal granularity.
Appendix~\ref{app:unfiltered} shows that ROSA remains the best causal method
when they are scored too.

\begin{table}[!htbp]
\centering
\caption{Coverage of seen-conditioned future evaluation, computed once from the seed-0 ROSA protocol metadata because block membership and labels are seed- and method-independent. Excluded samples have labels absent from the causal prefix.}
\label{tab:appendix_seen_coverage}
\setlength{\tabcolsep}{4pt}
\adjustbox{max width=\linewidth}{%
\begin{tabular}{llrrrrr}
\toprule
\bf Dataset & \bf Split & \bf Origins & \bf Future & \bf Scored & \bf Excl. & \bf Invalid / one-class \\
\midrule
BCI2a & tb6 & 18 & 1728 & 1728 & 0 (0.00\%) & 0 / 0 \\
BCI2a & tb8 & 27 & 1944 & 1944 & 0 (0.00\%) & 0 / 0 \\
BCI2a & tb10 & 36 & 2052 & 2052 & 0 (0.00\%) & 0 / 0 \\
ISRUC & tb6 & 20 & 3374 & 3277 & 97 (2.87\%) & 0 / 0 \\
ISRUC & tb8 & 30 & 3796 & 3770 & 26 (0.68\%) & 0 / 0 \\
ISRUC & tb10 & 40 & 4046 & 3976 & 70 (1.73\%) & 0 / 0 \\
HMC & tb6 & 20 & 3666 & 3666 & 0 (0.00\%) & 0 / 0 \\
HMC & tb8 & 30 & 4128 & 4128 & 0 (0.00\%) & 0 / 0 \\
HMC & tb10 & 40 & 4410 & 4410 & 0 (0.00\%) & 0 / 0 \\
\bottomrule
\end{tabular}%
}
\end{table}

\myPara{Discussion.}
\cref{tab:appendix_seen_coverage} shows that the chronological protocol does not
create degenerate evaluations. All 261 origins are valid and score at least
two classes, and the only exclusions affect fewer than 3\% of the ISRUC future
samples. Preserving temporal order therefore costs almost no evaluable data.
This supports the claim of \cref{sec:benchmark} that causal evaluation is
practical as well as faithful to how EEG systems are used in long-term deployment.

\FloatBarrier
\section{Implementation and Computational Details}
\label{app:impl}

\subsection{Experimental Configuration}

\cref{tab:appendix_configuration} lists the configuration of all reported ROSA
results, using the component names of the main paper. The same values are used
for every subject, seed, and temporal granularity. Two choices favor the
baselines rather than ROSA. ROSA adapts each block for 10 epochs, whereas the
standard causal baselines and Joint use 20, and the router has no tuned
temperature because its scaling \(\sqrt{B}/2\) is fixed.

\begin{table*}[!htbp]
\centering
\caption{Experimental configuration used for the reported results. Reader-facing terminology follows the main paper.}
\label{tab:appendix_configuration}
\setlength{\tabcolsep}{5pt}
\resizebox{\linewidth}{!}{
\begin{tabular}{lll}
\toprule
\bf Group & \bf Item & \bf Value \\
\midrule
Backbone & Pretrained encoder / position bank & ReVE base / ReVE position bank \\
Protocol & Temporal granularities & tb6, tb8, tb10 \\
Protocol & Rolling origin & 1 warm-up block; 3/4/5 history blocks; 1 future block; stride 1 \\
Protocol & Block use & Whole-block adaptation and complete future-block evaluation \\
Protocol & Seeds & $\{0,1,42,2024,2025\}$ \\
Optimization & ROSA batch size / epochs & 64 / 10 \\
Optimization & Standard causal-baseline batch size / epochs & 64 / 20 \\
Optimization & Joint batch size / epochs & 64 / 20 \\
Optimization & RanPAC & Batch size 64; 5 epochs on BCI2a and 20 on sleep datasets \\
Optimization & ROSA optimizers & AdamW for block adaptation; SGD (momentum 0.9) for consolidation \\
Optimization & ROSA learning rates & $5\!\times\!10^{-4}$ (head), $10^{-3}$ (consolidation) \\
Optimization & Weight decay / gradient clipping & 0.01 / 1.0 \\
LoRA & Rank / scale / dropout & $r=8$, scale 16, dropout 0.1 \\
LoRA & Injection & Key and value components of the fused \texttt{to\_qkv} projection \\
LoRA & Causal warm start & Mean of previous adapter slots \\
Consolidation & Epochs / learning rate & 10 / $10^{-3}$ \\
Consolidation & Synthetic features per class & $K_{\mathrm{syn}}=64$ \\
Head ensemble & EMA weight & $\beta=0.9$ \\
Router & Reference distribution & Class-conditioned diagonal Gaussian in frozen ReVE space \\
Router & Variance floor / input normalization & $10^{-4}$ / disabled \\
Inference & Head fusion & Element-wise maximum of online- and EMA-head probabilities \\
Prediction space & Adaptation / inference & Current-block label scope / dataset-level label space \\
\bottomrule
\end{tabular}
}
\end{table*}

\myPara{Link to the Design.}
The configuration mirrors the three requirements of \cref{sec:method}.
Plasticity comes from rank-8 LoRA on the key and value projections only, which
keeps each new slot lightweight (\cref{sec:plasticity}). Stability comes from
consolidation with 64 pseudo-features per class sampled from stored statistics,
without any raw EEG (\cref{sec:stability}). Task-free inference relies on
class-conditioned Gaussians in the frozen ReVE space with a fixed variance
floor and no learned parameters (\cref{sec:router}).

\subsection{Baseline Implementation Notes}

\myPara{Shared Protocol.}
All methods use the same chronological blocks, rolling origins, subjects,
random seeds, ReVE backbone, and label masks. Differences in Future BAcc
therefore arise from the adaptation method alone.

\myPara{Joint.}
The offline Joint reference pools the raw warm-up/history EEG inside each
origin and retrains on it. It shows what full access to past raw data achieves
and is not included when ranking causal continual methods.

\myPara{HiDe-LoRA.}
HiDe-LoRA originally replays raw exemplars. We replace this memory with
block--class diagonal Gaussian feature statistics and sampled pseudo-features,
while keeping its context-specific adapters. This places HiDe-LoRA under the
same no-raw-EEG-storage constraint as ROSA and makes it the closest
multi-slot control.

\subsection{Computational Comparison}

\cref{tab:computational_comparison} reports analytical inference FLOPs,
persistent method-state memory, and optimizer-visible parameters.

\myPara{Where the Cost Comes From.}
ROSA performs one frozen reference pass for routing and two routed adapter
passes under top-\(2\) routing, so its FLOPs are about three times those of a
single forward pass (37.69--87.75 versus 12.52--29.16 GFLOPs). Its persistent
state includes the frozen routing encoder, the adapter slots, the compact
routing and consolidation statistics, the online head, and the EMA heads, but
no raw EEG samples of any earlier block.

\myPara{Comparison.}
ROSA uses the same number of trainable parameters as HiDe-LoRA, and its
persistent memory of 186--239 MB is comparable to the 176--233 MB of HiDe-LoRA
and InfLoRA, while it stores no raw EEG. The measured latency in
Appendix~\ref{app:cost} shows that the extra passes remain far below the
duration of an EEG window.
ROSA therefore obtains the gains of \cref{tab:main_results} at the parameter
and memory budget of an existing multi-slot method. This indicates
that the gain stems from how slots are adapted, consolidated, and
retrieved rather than from additional capacity.

\begin{table}[!htbp]
\centering
\caption{Computational comparison. FLOPs are analytical single-sample inference costs; memory is persistent method state beyond the shared ReVE backbone after five adapted blocks; parameters are optimizer-visible. Ranges span BCI2a, ISRUC, and HMC. One multiply-accumulate (MAC) operation is counted as two FLOPs, following common practice.}
\label{tab:computational_comparison}
\setlength{\tabcolsep}{4pt}
\adjustbox{max width=\linewidth}{%
\begin{tabular}{lrrr}
\toprule
\bf Method & \bf GFLOPs/sample $\downarrow$ & \bf Memory (MB) $\downarrow$ & \bf Params (M) $\downarrow$ \\
\midrule
Head-Only & 12.52--29.16 & 0.90--2.43 & 0.225--0.608 \\
RanPAC & 12.52--29.16 & 2.11--2.12 & 0.000--0.000 \\
SeqLoRA & 12.62--29.37 & 3.06--4.60 & 0.766--1.149 \\
O-LoRA & 12.62--29.37 & 15.32--16.85 & 0.766--1.149 \\
LwF & 12.62--29.37 & 144.51--147.57 & 0.766--1.149 \\
EWC & 12.62--29.37 & 33.70--50.55 & 0.766--1.149 \\
SD-LoRA & 13.00--30.23 & 11.71--13.25 & 0.676--1.059 \\
LoRA-Sub & 13.00--30.23 & $\geq$11.71--13.25 & 0.766--1.149 \\
HiDe-LoRA & 25.11--58.45 & 176.23--181.90 & 4.551--4.934 \\
\textbf{ROSA (Ours)} & 37.69--87.75 & 185.60--239.21 & 4.551--4.934 \\
InfLoRA & 12.52--29.16 & $\leq$231.59--233.12 & 0.586--0.969 \\
KeepLoRA & 12.55--29.23 & $\leq$93.72--95.25 & 0.315--0.698 \\
\bottomrule
\end{tabular}%
}
\end{table}

\FloatBarrier
\section{ROSA Training and Inference}
\label{app:alg}

\myPara{Training.}
\cref{alg:rosa_training} processes the blocks of one rolling origin in
chronological order. For each block, ROSA initializes a new adapter slot by
causal warm start and adapts this slot together with the online head under the
current-block label mask. After every update step, it moves the block-specific
snapshot toward the online head by EMA. It then freezes the slot and stores
class-conditioned statistics in both the adaptive and the frozen reference
space. Finally, it consolidates the online head on pseudo-features sampled from
the statistics of all blocks seen so far. The raw EEG of a block is not needed
after its statistics are stored, so the memory of ROSA never contains any raw recordings.

\myPara{Inference.}
\cref{alg:rosa_inference} scores every adapted block by the class-conditioned
likelihood of the test sample in the frozen reference space, standardizes the
scores, and keeps the top-\(k\) blocks. For each selected block, it fuses the
online head and the block snapshot by an element-wise maximum of their
probabilities and weights the result by the routing weight. No block identity
is required at any step, neither for routing nor for head fusion.

\myPara{Link to the Constraints.}
The two procedures make the constraints of the setting explicit. Training
never revisits the raw EEG of an earlier block, since consolidation uses only
stored statistics, and inference never uses a block identity. ROSA thus
satisfies by construction the raw-EEG-free and task-free requirements stated in
\cref{sec:method}.

\begin{algorithm}[!htbp]
\small
\caption{ROSA continual training for one rolling origin}
\label{alg:rosa_training}
\begin{algorithmic}[1]
\Require Frozen encoder \(f_\theta\); online head \(g_\psi\);
chronological adaptation blocks \(\{\mathcal{D}^{\mathrm{tr}}_b\}_{b=1}^{H}\);
adaptation and consolidation epochs \(E_{\mathrm{adapt}},E_{\mathrm{con}}\);
EMA weight \(\beta\); pseudo-feature budget \(K_{\mathrm{syn}}\)
\Ensure Adapters \(\{\Delta_b\}\), EMA heads \(\{g_{\phi_b}\}\),
adaptive statistics \(\mathcal{S}\), reference statistics \(\mathcal{R}\),
and consolidated head \(g_\psi\)
\State \(\mathcal{S},\mathcal{R},\mathcal{T}_{\mathrm{adapt}},
\mathcal{Y}_{\mathrm{seen}}\gets\varnothing\)
\For{\(b=1,\ldots,H\)}
    \State \(\mathcal{A}_b\gets
    \{y:(x,y)\in\mathcal{D}^{\mathrm{tr}}_b\}\)
    \State \(\Delta_b\gets\operatorname{LoRAInit}()\) if \(b=1\);
    otherwise \(\Delta_b\gets (b-1)^{-1}\sum_{j<b}\Delta_j\)
    \State \(\phi_b\gets\psi\)
    \For{\(e=1,\ldots,E_{\mathrm{adapt}}\)}
        \For{each minibatch \(\mathcal{B}\subset
        \mathcal{D}^{\mathrm{tr}}_b\)}
            \State \(h_i\gets f_{\theta+\Delta_b}(x_i)\),
            \(\quad (x_i,y_i)\in\mathcal{B}\)
            \State \(\displaystyle
            (\Delta_b,\psi)\gets
            \operatorname{Update}_{\Delta_b,\psi}
            \frac{1}{|\mathcal{B}|}\sum_{i\in\mathcal{B}}
            \mathrm{CE}\!\left(g_\psi(h_i)+m_{\mathcal{A}_b},y_i\right)\)
            \State \(\phi_b\gets\beta\phi_b+(1-\beta)\psi\)
        \EndFor
    \EndFor
    \State Freeze \(\Delta_b\)
    \For{\(c\in\mathcal{A}_b\)}
        \State Store
        \(\mathcal{S}_{b,c}=(\mu_{b,c},\nu_{b,c})\)
        from \(f_{\theta+\Delta_b}(x)\) with \(y=c\)
        \State Store
        \(\mathcal{R}_{b,c}=(\mu^{\mathrm{ref}}_{b,c},
        \nu^{\mathrm{ref}}_{b,c},n_{b,c})\)
        from \(f_\theta(x)\) with \(y=c\)
    \EndFor
    \State \(\mathcal{Y}_{\mathrm{seen}}\gets
    \mathcal{Y}_{\mathrm{seen}}\cup\mathcal{A}_b\)
    \For{\(e=1,\ldots,E_{\mathrm{con}}\)}
        \State \(\displaystyle
        \tilde h_{j,c,k}\gets
        \mu_{j,c}+\xi_k\odot\sqrt{\nu_{j,c}},
        \quad \xi_k\sim\mathcal{N}(0,I)\)
        \State \(\displaystyle
        \widetilde{\mathcal{D}}_{\leq b}\gets
        \left\{(\tilde h_{j,c,k},c):
        j\leq b,\ c\in\mathcal{A}_j,\
        k\leq K_{\mathrm{syn}}\right\}\)
        \State \(\displaystyle
        \mathcal{L}_{\mathrm{con}}\gets
        \frac{1}{|\widetilde{\mathcal{D}}_{\leq b}|}
        \sum_{(\tilde h,\tilde y)\in\widetilde{\mathcal{D}}_{\leq b}}
        \mathrm{CE}\!\left(
        g_\psi(\tilde h)+m_{\mathcal{Y}_{\mathrm{seen}}},
        \tilde y\right)\)
        \State \(\psi\gets
        \operatorname{Update}_{\psi}(\mathcal{L}_{\mathrm{con}})\)
    \EndFor
    \State \(\mathcal{T}_{\mathrm{adapt}}\gets
    \mathcal{T}_{\mathrm{adapt}}\cup\{b\}\)
\EndFor
\State \Return
\(\{\Delta_b,g_{\phi_b}\}_{b\in\mathcal{T}_{\mathrm{adapt}}},
g_\psi,\mathcal{S},\mathcal{R}\)
\end{algorithmic}
\end{algorithm}

\begin{algorithm}[!htbp]
\small
\caption{ROSA task-free inference}
\label{alg:rosa_inference}
\begin{algorithmic}[1]
\Require Test sample \(x\); \(f_\theta\); \(g_\psi\);
\(\{\Delta_b,g_{\phi_b}\}_{b\in\mathcal{T}_{\mathrm{adapt}}}\);
reference statistics \(\mathcal{R}\); top-\(k\) value \(k\);
total block count \(B\); dataset-level label space \(\mathcal{Y}\);
numerical floors \(\varepsilon_r,\varepsilon_s>0\)
\Ensure Prediction \(\hat y\)
\State \(z\gets f_\theta(x)\)
\For{\(b\in\mathcal{T}_{\mathrm{adapt}}\)}
    \For{\(c\in\mathcal{A}_b\)}
        \State \(\tilde\nu^{\mathrm{ref}}_{b,c,d}\gets
        \max(\nu^{\mathrm{ref}}_{b,c,d},\varepsilon_r)\)
        \State \(\displaystyle
        \ell_{b,c}\gets-\frac{1}{2}\sum_d
        \left[
        \frac{(z_d-\mu^{\mathrm{ref}}_{b,c,d})^2}
        {\tilde\nu^{\mathrm{ref}}_{b,c,d}}
        +\log\tilde\nu^{\mathrm{ref}}_{b,c,d}
        \right]\)
    \EndFor
    \State \(\displaystyle
    s_b\gets
    \log\sum_{c\in\mathcal{A}_b}\exp(\ell_{b,c})
    -\log|\mathcal{A}_b|\)
\EndFor
\State \(\displaystyle
\bar s_b\gets
\frac{s_b-\operatorname{mean}_{j\in\mathcal{T}_{\mathrm{adapt}}}s_j}
{\max\!\left(
\operatorname{std}_{j\in\mathcal{T}_{\mathrm{adapt}}}s_j,
\varepsilon_s\right)}\)
\State \(\mathcal{K}_k(x)\gets
\operatorname{TopK}_{b\in\mathcal{T}_{\mathrm{adapt}}}(\bar s_b,k)\)
\State \(\displaystyle
\alpha_b\gets
\operatorname{softmax}_{b\in\mathcal{K}_k(x)}
\left(\frac{\sqrt{B}}{2}\bar s_b\right)\)
\State \(q\gets\mathbf{0}\)
\For{\(b\in\mathcal{K}_k(x)\)}
    \State \(h_b\gets f_{\theta+\Delta_b}(x)\)
    \State \(p_b^{\mathrm{on}}\gets
    \operatorname{softmax}\!\left(g_\psi(h_b)\right)\)
    \State \(p_b^{\mathrm{ema}}\gets
    \operatorname{softmax}\!\left(g_{\phi_b}(h_b)\right)\)
    \State \(r_{b,c}\gets
    \max\!\left(p_{b,c}^{\mathrm{on}},p_{b,c}^{\mathrm{ema}}\right),
    \quad c\in\mathcal{Y}\)
    \State \(q\gets q+\alpha_b r_b\)
\EndFor
\State \Return \(\hat y=\arg\max_{c\in\mathcal{Y}}q_c\)
\end{algorithmic}
\end{algorithm}

\FloatBarrier
\section{Additional Continual-Learning Metrics}
\label{app:metrics}

Future BAcc measures adaptation to the next block. The following metrics test
whether this adaptation comes at the expense of earlier blocks and how much it
adds to the pretrained model. Besides Future BAcc, we report gain over the
frozen pretrained model, forgetting, and backward transfer (BWT). For a rolling origin, gain is the
difference between the adapted model's Future BAcc and the frozen model's
Future BAcc on the same future block. Let \(R_{j,t}\) denote the balanced
accuracy on an earlier history block \(j\) after update \(t\). Forgetting is
\[
\frac{1}{|\mathcal{H}|}\sum_{j\in\mathcal{H}}
\left(\max_{\tau\leq t}R_{j,\tau}-R_{j,t}\right),
\]
and BWT is
\[
\frac{1}{|\mathcal{H}|}\sum_{j\in\mathcal{H}}
\left(R_{j,t}-R_{j,j}\right),
\]
where \(R_{j,j}\) is measured immediately after learning block \(j\).
\cref{tab:appendix_additional_metrics} equally averages each metric over the
nine dataset--granularity settings. ROSA provides the highest causal Future
BAcc and the largest gain over the frozen model ($0.3166$ versus at most
$0.2752$), together with the lowest forgetting ($0.0341$ versus
$0.0469$--$0.1572$). ROSA therefore improves on future blocks without trading
away earlier ones. LwF
has the highest BWT, but its substantially lower Future BAcc exposes a
stability--plasticity imbalance: retaining earlier behavior alone does not
imply effective adaptation to future blocks.

\begin{table}[!htbp]
\centering
\caption{Additional continual-learning metrics, equally averaged over the nine dataset--granularity settings. Future BAcc, gain over the frozen backbone, and BWT are higher-is-better; forgetting is lower-is-better. Joint has no sequential forgetting or frozen-reference comparison under its offline pooled-prefix protocol, so these entries are marked with a dash.}
\label{tab:appendix_additional_metrics}
\setlength{\tabcolsep}{4pt}
\adjustbox{max width=\linewidth}{%
\begin{tabular}{lrrrr}
\toprule
\bf Method & \bf Future BAcc $\uparrow$ & \bf Gain $\uparrow$ & \bf Forgetting $\downarrow$ & \bf BWT $\uparrow$ \\
\midrule
Joint & 0.5536 & -- & -- & -- \\
EWC & 0.4801 & 0.2752 & 0.1382 & -0.1241 \\
LwF & 0.4132 & 0.2082 & 0.0469 & \textbf{0.0290} \\
Head-Only & 0.4662 & 0.2456 & 0.1485 & -0.1337 \\
O-LoRA & 0.4621 & 0.2571 & 0.1484 & -0.1344 \\
InfLoRA & 0.4692 & 0.2486 & 0.1466 & -0.1328 \\
LoRA-Sub & 0.4641 & 0.2591 & 0.1449 & -0.1310 \\
SeqLoRA & 0.4635 & 0.2586 & 0.1463 & -0.1316 \\
SD-LoRA & 0.4028 & 0.1823 & 0.1572 & -0.1499 \\
KeepLoRA & 0.4767 & 0.2562 & 0.1342 & -0.1308 \\
HiDe-LoRA & 0.4212 & 0.2162 & 0.1239 & -0.1121 \\
RanPAC & 0.4868 & 0.2551 & 0.1020 & -0.0106 \\
\textbf{ROSA (Ours)} & \textbf{0.5215} & \textbf{0.3166} & \textbf{0.0341} & -0.0066 \\
\bottomrule
\end{tabular}%
}
\end{table}

\myPara{Discussion.}
The two ends of \cref{tab:appendix_additional_metrics} correspond to the two
requirements of ROSA. The largest gain over the frozen model reflects the
plasticity of block-wise adaptation (\cref{sec:plasticity}), and the lowest
forgetting reflects the stability of statistic-based consolidation
(\cref{sec:stability}). Methods that score well on only one side, such as LwF
on BWT, do not reach the Future BAcc of ROSA, which shows that both
requirements must be met at the same time.

\FloatBarrier
\section{Additional Comparisons and Deployment Analyses}
\label{app:extra}

This section tests the main results further: robustness to the
scoring rule (\ref{app:unfiltered}), alternatives outside continual learning
(\ref{app:noncl}), the accuracy of task-free retrieval (\ref{app:router}),
adaptation without resets (\ref{app:noreset}), and cost and privacy
(\ref{app:cost}).

\subsection{Unfiltered Evaluation}
\label{app:unfiltered}

Seen-conditioned filtering affects only ISRUC, so this check is needed only
there. \cref{tab:appendix_unfiltered} scores all future samples, including
those whose labels are absent from the causal prefix. Such classes lower all
causal methods alike, and ROSA remains ahead of the strongest causal baseline
at every granularity, by 2.09, 1.05, and 1.71 pp for tb6, tb8, and tb10. The
filter therefore does not drive the ranking. The advantage reported in
\cref{tab:main_results} thus reflects adaptation, not the scoring
rule.

\begin{table}[!htbp]
\centering
\caption{Unfiltered Future BAcc on ISRUC, computed on all future samples. The
baseline row is the strongest causal baseline for each granularity under the same label mask and exactly the same set of scored future samples.}
\label{tab:appendix_unfiltered}
\setlength{\tabcolsep}{6pt}
\begin{tabular}{lccc}
\toprule
Method & tb6 & tb8 & tb10 \\
\midrule
Strongest baseline & 0.5920 & 0.5819 & 0.5704 \\
ROSA & \textbf{0.6129} & \textbf{0.5924} & \textbf{0.5875} \\
\bottomrule
\end{tabular}
\end{table}

\subsection{Comparison Beyond CL Baselines}
\label{app:noncl}

The main comparison uses CL methods. A natural question is whether simpler
EEG practice, raw replay, or domain-incremental selection would suffice for continual within-subject
adaptation.

\myPara{Classic EEG Adaptation.}
Head-Only and SeqLoRA already correspond to two standard practices, namely
classifier recalibration and per-session supervised fine-tuning.
\cref{tab:appendix_noncl} adds classic within-subject EEG adaptation on the
class-imbalanced ISRUC streams. Euclidean alignment~\cite{he2020transfer}
re-centers the EEG covariance, and adaptive channel normalization standardizes
each channel. Both are estimated causally from the observed blocks and combined
with Head-Only or SeqLoRA. Recent-block recalibration retrains the classifier
on the latest block only. Alignment and normalization correct marginal shift,
but they keep a single decision rule and cannot recall the rule of an earlier
regime. The best of them still stays 3.8 pp below ROSA, and recalibration on
the latest block performs worst because it discards all earlier blocks of the subject.
These results support the motivation of \cref{sec:benchmark}. Within-subject
drift is not only a marginal shift that alignment can remove, but a sequence of
regimes that must be retained and retrieved.

\begin{table}[!htbp]
\centering
\caption{Classic within-subject EEG adaptation on ISRUC. Each entry is the mean
Future BAcc over tb6, tb8, and tb10.}
\label{tab:appendix_noncl}
\setlength{\tabcolsep}{6pt}
\begin{tabular}{lc}
\toprule
Method & Future BAcc \\
\midrule
Euclidean alignment + Head-Only & 0.5598 \\
Euclidean alignment + SeqLoRA & 0.5542 \\
Channel normalization + Head-Only & 0.5422 \\
Most-recent-block recalibration & 0.4494 \\
ROSA & \textbf{0.5979} \\
\bottomrule
\end{tabular}
\end{table}

\myPara{Raw Replay.}
Experience replay keeps a fraction of the raw history samples and trains on
them together with each new block. With buffers of 5\%, 10\%, and 25\% of the
raw history, it matches ROSA only at 25\%, which corresponds to 6--22 MB of
raw EEG. ROSA reaches this accuracy while storing no raw EEG, which
matters for privacy and for wearable devices that cannot retain long recordings across many sessions
of the same individual user.

\myPara{Domain-Incremental Selection.}
An S-Prompts-style baseline~\cite{wang2022sprompts} trains one LoRA per block
and selects a block at test time by class-agnostic K-means prototypes. It
obtains $0.4510$ over the nine settings, compared with $0.5215$ for ROSA. In
our setting, all blocks share the same labels while their features drift, so
class-agnostic prototypes mix class and block variation. ROSA scores each block
by class-conditioned statistics and separates both.

\myPara{Single Adapter.}
A single-adapter SeqLoRA with the same consolidation and EMA head reaches
$0.5096$, below the $0.5137$ of ROSA without the router. One slot per
block helps beyond consolidation and the head ensemble.

\subsection{Router Diagnostics}
\label{app:router}

For samples of history blocks, the true source block is known. We route these
samples exactly as at test time and count how often the top-1 block equals the
source. On ISRUC, the router selects the source block with 94.05\%, 94.79\%,
and 95.62\% top-1 accuracy on tb6, tb8, and tb10 (94.82\% on average).
Accuracy even rises at finer granularity, although more blocks compete. The
class-conditioned reference statistics therefore separate temporal regimes
well, and block-specific snapshots are retrieved reliably without access to any block
identity at test time.
This supports \cref{sec:router}, which locates temporal regimes
in a frozen reference space that stays stable as the adapters change.

\subsection{Adaptation without Resets}
\label{app:noreset}

The rolling-origin protocol resets the model at every origin. To test
adaptation along the full timeline, we run ROSA test-then-train over all
blocks of each subject without resets. Each block is first used as the future
block for the model trained on all earlier blocks and is then learned, so the
number of slots grows with the timeline. Future BAcc is $0.3693$, $0.5854$, and
$0.5899$ on BCI2a, ISRUC, and HMC. These values stay close to the
rolling-origin means of $0.3906$, $0.5979$, and $0.5760$, and HMC even
improves with the longer history. Persistent memory grows linearly by 2.34,
5.43--5.92, and 3.62--4.01 MB per block, respectively, because each block adds
one slot, one head snapshot, and its statistics. ROSA thus
extends beyond the fixed windows of the benchmark and remains practical over a
full recording timeline.

\subsection{Latency and Privacy}
\label{app:cost}

\myPara{Latency.}
ROSA needs one reference pass and \(k\) adapter passes per sample. Its
inference latency is 2.22 ms per EEG epoch, which is three orders of magnitude
below the 4 s and 30 s windows of the datasets and suits online use. Using
\(k=1\) reduces the cost from three to two Head-Only passes for only a 0.12 pp drop in Future BAcc
(\cref{tab:appendix_topk_tb}).

\myPara{Privacy.}
Each stored block--class statistic averages 17.2, 29.3, and 30.7 segments on
BCI2a, ISRUC, and HMC, so no individual segment is stored. ROSA is also
compatible with differential-privacy noise. Adding Gaussian noise to the
statistics on BCI2a tb10 with noise multipliers 2, 4, and 8 gives Future BAcc
of $0.3757$, $0.3775$, and $0.3724$, within 1.5 pp of the $0.3870$ obtained
without noise. Together with the latency results, this shows
that ROSA suits personalized deployment without storing raw EEG, which is the central
constraint of the setting in \cref{sec:benchmark}.

\FloatBarrier
\section{Detailed Component Analysis}
\label{app:component}

\subsection{Independent Component Ablations}

\cref{tab:appendix_component_ablation} defines each intervention using the
reader-facing component names from the main paper. Every row is an independent
ablation of Full ROSA: exactly one component changes and all other settings
remain fixed.

\begin{table*}[!htbp]
\centering
\caption{Definitions of the independent ROSA ablations. All non-targeted components and optimization settings are unchanged.}
\label{tab:appendix_component_ablation}
\setlength{\tabcolsep}{5pt}
\resizebox{\linewidth}{!}{
\begin{tabular}{lp{\textwidth}}
\toprule
\bf Variant & \bf Intervention \\
\midrule
Full ROSA & Complete model used in the main comparison. \\
w/o Warm Start & Each new LoRA slot keeps its standard initialization instead of using the causal mean of previous slots. \\
w/o Router & Bypass distribution-guided soft routing and use the latest causally available adapter slot for every sample. \\
w/o Head Ensemble & Remove the block-specific EMA head and predict with the consolidated online head only. \\
w/o Consolidation & Disable statistic-based head consolidation after each block; the shared head is updated only during block adaptation. \\
\bottomrule
\end{tabular}
}
\end{table*}

Each variant removes the mechanism behind one design claim of
\cref{sec:method}. Warm Start concerns the initialization of new slots for
plasticity (\cref{sec:plasticity}), Consolidation concerns stability without
raw EEG (\cref{sec:stability}), and the Router and the Head Ensemble together
realize the task-free retrieval of block-specific snapshots
(\cref{sec:router}).

\cref{tab:rosa_main_ablation} expands the dataset-mean table in the main paper
into all nine dataset--granularity settings. Full ROSA has the best overall
average. Removing the Head Ensemble and Consolidation causes the largest
average reductions, followed by the Router and Warm Start.
These effects are systematic rather than driven by a single setting. Removing
the Head Ensemble or Consolidation lowers performance in all nine settings,
and removing the Router in eight of nine.

\myPara{Dataset Patterns.}
The components matter most where their mechanism is needed. Removing the Head
Ensemble hurts ISRUC most, by 3.15 pp, which indicates that block-specific
decision rules are important when sleep-stage distributions shift between
blocks. Removing Consolidation hurts HMC most, by 2.81 pp, where earlier
blocks are otherwise overwritten by later ones. Warm Start also helps mainly
on HMC, by 1.16 pp, where new slots reuse earlier ones.

\begin{table*}[!htbp]
\centering
\caption{Full component ablation by dataset and temporal granularity. Each cell reports the mean $\pm$ standard deviation across five seeds after subject-macro averaging within each seed. Each variant changes one component of Full ROSA; higher Future BAcc is better.}
\label{tab:rosa_main_ablation}
\setlength{\tabcolsep}{3.5pt}
\resizebox{\textwidth}{!}{%
\begin{tabular}{lcccccccccc}
\toprule
\multirow{2}{*}{\bf Setting}
& \multicolumn{3}{c}{\bf BCI2a}
& \multicolumn{3}{c}{\bf ISRUC}
& \multicolumn{3}{c}{\bf HMC}
& \multirow{2}{*}{\bf Overall} \\
\cmidrule(lr){2-4} \cmidrule(lr){5-7} \cmidrule(lr){8-10}
& tb6 & tb8 & tb10 & tb6 & tb8 & tb10 & tb6 & tb8 & tb10 & \\
\midrule
Full ROSA & \textbf{0.399 $\pm$ 0.006} & \textbf{0.386 $\pm$ 0.002} & 0.387 $\pm$ 0.003 & 0.621 $\pm$ 0.017 & \textbf{0.596 $\pm$ 0.020} & 0.577 $\pm$ 0.013 & \textbf{0.587 $\pm$ 0.008} & \textbf{0.578 $\pm$ 0.009} & 0.563 $\pm$ 0.008 & \textbf{0.5215} \\
w/o Warm Start & 0.398 $\pm$ 0.003 & 0.383 $\pm$ 0.007 & \textbf{0.391 $\pm$ 0.005} & \textbf{0.621 $\pm$ 0.028} & 0.589 $\pm$ 0.015 & \textbf{0.579 $\pm$ 0.010} & 0.572 $\pm$ 0.014 & 0.560 $\pm$ 0.011 & 0.562 $\pm$ 0.009 & 0.5170 \\
w/o Router & 0.398 $\pm$ 0.006 & 0.374 $\pm$ 0.005 & 0.384 $\pm$ 0.004 & 0.619 $\pm$ 0.019 & 0.592 $\pm$ 0.020 & 0.568 $\pm$ 0.019 & 0.566 $\pm$ 0.004 & 0.559 $\pm$ 0.015 & \textbf{0.564 $\pm$ 0.011} & 0.5137 \\
w/o Head Ensemble & 0.394 $\pm$ 0.004 & 0.373 $\pm$ 0.008 & 0.378 $\pm$ 0.005 & 0.593 $\pm$ 0.019 & 0.558 $\pm$ 0.009 & 0.548 $\pm$ 0.010 & 0.554 $\pm$ 0.011 & 0.562 $\pm$ 0.013 & 0.550 $\pm$ 0.005 & 0.5012 \\
w/o Consolidation & 0.389 $\pm$ 0.002 & 0.375 $\pm$ 0.006 & 0.387 $\pm$ 0.005 & 0.605 $\pm$ 0.021 & 0.588 $\pm$ 0.009 & 0.546 $\pm$ 0.008 & 0.561 $\pm$ 0.008 & 0.533 $\pm$ 0.004 & 0.550 $\pm$ 0.016 & 0.5038 \\
\bottomrule
\end{tabular}%
}
\end{table*}

\subsection{Single-Component Additions}

The independent removals start from the complete model. To show what each
major component contributes to a weaker common base, \cref{tab:appendix_component_interaction}
instead adds the Router, Head Ensemble, or Consolidation individually. The base
retains block-wise LoRA adaptation and Causal Warm Start, but excludes all three
tested components. Consolidation adds 2.18 pp and the Head Ensemble 1.22 pp to
the base. The Router adds less on its own because, without block-specific
heads, it can only choose among adapters that share one head. Its main role
appears once snapshots exist, as the interaction removals below show. Because
the gain from a component depends on which other components are active, these
addition effects should not be summed to predict the overall score of the full ROSA model.
Adding the Head Ensemble improves all nine settings and adding Consolidation
improves eight of nine, so both mechanisms help even on a weak base. This
supports their roles as the main sources of the gains claimed in the main
paper for both plasticity and stability.

\begin{table*}[!htbp]
\centering
\caption{Single-component additions to the same base adaptation pipeline. The base retains block-wise LoRA adaptation and causal warm start, but excludes routing, the temporal head ensemble, and statistic-based head consolidation. Higher Future BAcc is better.}
\label{tab:appendix_component_interaction}
\setlength{\tabcolsep}{3.5pt}
\resizebox{\textwidth}{!}{%
\begin{tabular}{lcccccccccc}
\toprule
\multirow{2}{*}{\bf Setting}
& \multicolumn{3}{c}{\bf BCI2a}
& \multicolumn{3}{c}{\bf ISRUC}
& \multicolumn{3}{c}{\bf HMC}
& \multirow{2}{*}{\bf Overall} \\
\cmidrule(lr){2-4} \cmidrule(lr){5-7} \cmidrule(lr){8-10}
& tb6 & tb8 & tb10 & tb6 & tb8 & tb10 & tb6 & tb8 & tb10 & \\
\midrule
Base adaptation & 0.378 $\pm$ 0.004 & 0.364 $\pm$ 0.005 & 0.372 $\pm$ 0.002 & 0.568 $\pm$ 0.031 & 0.551 $\pm$ 0.016 & 0.511 $\pm$ 0.014 & 0.534 $\pm$ 0.017 & 0.492 $\pm$ 0.010 & 0.514 $\pm$ 0.021 & 0.4761 \\
Base + Router & 0.381 $\pm$ 0.004 & 0.365 $\pm$ 0.007 & 0.377 $\pm$ 0.006 & 0.568 $\pm$ 0.029 & 0.556 $\pm$ 0.015 & 0.508 $\pm$ 0.014 & 0.532 $\pm$ 0.012 & 0.508 $\pm$ 0.007 & 0.522 $\pm$ 0.020 & 0.4797 \\
Base + Head Ensemble & 0.385 $\pm$ 0.003 & 0.367 $\pm$ 0.010 & \textbf{0.380 $\pm$ 0.006} & 0.589 $\pm$ 0.027 & \textbf{0.571 $\pm$ 0.010} & 0.531 $\pm$ 0.010 & 0.543 $\pm$ 0.013 & 0.506 $\pm$ 0.009 & 0.522 $\pm$ 0.017 & 0.4883 \\
Base + Consolidation & \textbf{0.395 $\pm$ 0.006} & \textbf{0.370 $\pm$ 0.006} & 0.371 $\pm$ 0.002 & \textbf{0.597 $\pm$ 0.012} & 0.559 $\pm$ 0.014 & \textbf{0.542 $\pm$ 0.008} & \textbf{0.552 $\pm$ 0.004} & \textbf{0.551 $\pm$ 0.011} & \textbf{0.545 $\pm$ 0.004} & \textbf{0.4979} \\
\bottomrule
\end{tabular}%
}
\end{table*}

\subsection{Interaction Removals}

\cref{tab:rosa_final_selected_interaction_ablation_by_tb} gives the
complementary removal view: combinations of Router, Head Ensemble, and
Consolidation are removed from Full ROSA and reported for every
dataset--granularity setting. These rows diagnose component interactions and should not be interpreted as additive effects, because the components share the same online head.

\myPara{Complementary and Overlapping Components.}
Removing the Head Ensemble and Consolidation together costs 4.18 pp, more than
the sum of their single removals (3.80 pp). Removing the Router and
Consolidation together costs 3.32 pp, also more than the sum of 2.55 pp.
Consolidation is therefore complementary to both other components. In
contrast, removing the Router and the Head Ensemble together costs 2.36 pp,
less than the sum of 2.81 pp. This overlap is expected, because the Router
serves to retrieve the block-specific snapshots of the Head Ensemble.
Full ROSA outperforms every two-component removal in all nine settings. The
three components therefore form an integrated design, in which consolidation
preserves a shared head and the router retrieves the block-specific snapshots beside it.

%

\begin{table*}[!htbp]
\centering
\caption{
Per-time-block results for the selected ROSA module ablations and interactions.
The metric is future balanced accuracy; each cell reports mean $\pm$ standard
deviation over seeds. The Overall column averages BCI2a, ISRUC, HMC, and
tb6/tb8/tb10.
}
\label{tab:rosa_final_selected_interaction_ablation_by_tb}
\setlength{\tabcolsep}{2.5pt}
\resizebox{\textwidth}{!}{%
\begin{tabular}{lcccccccccc}
\toprule
& \multicolumn{3}{c}{\bf BCI2a}
& \multicolumn{3}{c}{\bf ISRUC}
& \multicolumn{3}{c}{\bf HMC}
& \bf Overall \\
\cmidrule(lr){2-4} \cmidrule(lr){5-7} \cmidrule(lr){8-10}
\bf Setting
& tb6 & tb8 & tb10
& tb6 & tb8 & tb10
& tb6 & tb8 & tb10
& Avg. \\
\midrule
Full ROSA
& \textbf{0.3987} $\pm$ 0.0063
& \textbf{0.3862} $\pm$ 0.0022
& 0.3870 $\pm$ 0.0031
& \textbf{0.6210} $\pm$ 0.0173
& \textbf{0.5958} $\pm$ 0.0202
& \textbf{0.5769} $\pm$ 0.0130
& \textbf{0.5866} $\pm$ 0.0077
& \textbf{0.5783} $\pm$ 0.0087
& \textbf{0.5632} $\pm$ 0.0080
& \textbf{0.5215} \\

\midrule
\multicolumn{11}{l}{\textit{Single-module removal}} \\
w/o Warm Start
& 0.3975 $\pm$ 0.0033
& 0.3829 $\pm$ 0.0069
& \textbf{0.3907} $\pm$ 0.0049
& \textbf{0.6214} $\pm$ 0.0277
& 0.5887 $\pm$ 0.0151
& \textbf{0.5789} $\pm$ 0.0100
& 0.5719 $\pm$ 0.0141
& 0.5597 $\pm$ 0.0115
& 0.5617 $\pm$ 0.0085
& 0.5170 \\
w/o Router
& 0.3980 $\pm$ 0.0061
& 0.3738 $\pm$ 0.0045
& 0.3837 $\pm$ 0.0040
& 0.6189 $\pm$ 0.0185
& 0.5924 $\pm$ 0.0199
& 0.5681 $\pm$ 0.0187
& 0.5656 $\pm$ 0.0036
& 0.5590 $\pm$ 0.0149
& \textbf{0.5639} $\pm$ 0.0110
& 0.5137 \\
w/o Head Ensemble
& 0.3940 $\pm$ 0.0037
& 0.3729 $\pm$ 0.0075
& 0.3783 $\pm$ 0.0052
& 0.5927 $\pm$ 0.0195
& 0.5582 $\pm$ 0.0092
& 0.5483 $\pm$ 0.0098
& 0.5540 $\pm$ 0.0105
& 0.5623 $\pm$ 0.0131
& 0.5502 $\pm$ 0.0049
& 0.5012 \\
w/o Consolidation
& 0.3891 $\pm$ 0.0024
& 0.3749 $\pm$ 0.0060
& 0.3868 $\pm$ 0.0054
& 0.6052 $\pm$ 0.0206
& 0.5879 $\pm$ 0.0091
& 0.5461 $\pm$ 0.0078
& 0.5606 $\pm$ 0.0083
& 0.5329 $\pm$ 0.0042
& 0.5504 $\pm$ 0.0160
& 0.5038 \\

\midrule
\multicolumn{11}{l}{\textit{Pairwise and higher-order interaction removal}} \\
w/o Router + Head Ensemble
& 0.3947 $\pm$ 0.0057
& 0.3699 $\pm$ 0.0058
& 0.3708 $\pm$ 0.0024
& 0.5970 $\pm$ 0.0117
& 0.5592 $\pm$ 0.0142
& 0.5419 $\pm$ 0.0077
& 0.5516 $\pm$ 0.0041
& 0.5506 $\pm$ 0.0109
& 0.5452 $\pm$ 0.0036
& 0.4979 \\
w/o Router + Consolidation
& 0.3854 $\pm$ 0.0029
& 0.3672 $\pm$ 0.0098
& 0.3795 $\pm$ 0.0056
& 0.5891 $\pm$ 0.0272
& 0.5709 $\pm$ 0.0098
& 0.5314 $\pm$ 0.0099
& 0.5429 $\pm$ 0.0128
& 0.5060 $\pm$ 0.0086
& 0.5218 $\pm$ 0.0174
& 0.4883 \\
w/o Head Ensemble + Consolidation
& 0.3810 $\pm$ 0.0038
& 0.3651 $\pm$ 0.0073
& 0.3773 $\pm$ 0.0060
& 0.5681 $\pm$ 0.0291
& 0.5560 $\pm$ 0.0151
& 0.5078 $\pm$ 0.0143
& 0.5316 $\pm$ 0.0122
& 0.5083 $\pm$ 0.0075
& 0.5224 $\pm$ 0.0197
& 0.4797 \\
w/o Router + Head Ensemble + Consolidation
& 0.3783 $\pm$ 0.0036
& 0.3644 $\pm$ 0.0055
& 0.3725 $\pm$ 0.0025
& 0.5682 $\pm$ 0.0305
& 0.5506 $\pm$ 0.0163
& 0.5114 $\pm$ 0.0136
& 0.5336 $\pm$ 0.0169
& 0.4917 $\pm$ 0.0096
& 0.5143 $\pm$ 0.0209
& 0.4761 \\
\bottomrule
\end{tabular}%
}
\end{table*}

\FloatBarrier
\section{Detailed Hyperparameter Sensitivity}
\label{app:hyper}

\cref{tab:appendix_lora_rank,tab:appendix_topk_tb,tab:appendix_ema_tb,tab:appendix_syn_tb}
report the complete sensitivity sweeps. Each cell first averages subjects
within a seed and then reports the mean and standard deviation across five
seeds. Bold denotes the best tested value in a column.

\myPara{Robustness.}
Every tested value of every hyperparameter, including the extremes
\(r=1\) and \(\beta=1\), keeps the overall mean above the 0.4956 of the
strongest causal baseline. The advantage of ROSA in \cref{tab:main_results}
thus needs no tuning.

\myPara{LoRA Rank.}
All ranks from \(r=1\) to \(r=16\) reach overall means between 0.5174 and
0.5215, and even \(r=1\) is only 0.41 pp below the default \(r=8\). The
advantage of ROSA therefore does not come from adapter capacity.

\begin{table*}[!htbp]
\centering
\caption{Detailed LoRA-rank sensitivity. The reported configuration uses $r=8$. Each cell is a five-seed mean $\pm$ standard deviation.}
\label{tab:appendix_lora_rank}
\setlength{\tabcolsep}{3.5pt}
\resizebox{\textwidth}{!}{%
\begin{tabular}{lcccccccccc}
\toprule
\multirow{2}{*}{\bf Setting}
& \multicolumn{3}{c}{\bf BCI2a}
& \multicolumn{3}{c}{\bf ISRUC}
& \multicolumn{3}{c}{\bf HMC}
& \multirow{2}{*}{\bf Overall} \\
\cmidrule(lr){2-4} \cmidrule(lr){5-7} \cmidrule(lr){8-10}
& tb6 & tb8 & tb10 & tb6 & tb8 & tb10 & tb6 & tb8 & tb10 & \\
\midrule
$r=1$ & 0.395 $\pm$ 0.007 & 0.381 $\pm$ 0.003 & 0.385 $\pm$ 0.002 & 0.613 $\pm$ 0.015 & 0.581 $\pm$ 0.014 & 0.569 $\pm$ 0.019 & \textbf{0.589 $\pm$ 0.015} & 0.573 $\pm$ 0.008 & 0.570 $\pm$ 0.009 & 0.5174 \\
$r=2$ & \textbf{0.402 $\pm$ 0.005} & 0.380 $\pm$ 0.003 & 0.388 $\pm$ 0.005 & 0.607 $\pm$ 0.025 & 0.592 $\pm$ 0.018 & 0.561 $\pm$ 0.016 & 0.584 $\pm$ 0.019 & 0.576 $\pm$ 0.012 & \textbf{0.576 $\pm$ 0.015} & 0.5185 \\
$r=4$ & 0.400 $\pm$ 0.005 & 0.376 $\pm$ 0.011 & 0.387 $\pm$ 0.007 & 0.615 $\pm$ 0.022 & 0.592 $\pm$ 0.011 & \textbf{0.582 $\pm$ 0.011} & 0.580 $\pm$ 0.011 & 0.573 $\pm$ 0.005 & 0.554 $\pm$ 0.011 & 0.5177 \\
$r=8$ & 0.399 $\pm$ 0.006 & 0.386 $\pm$ 0.002 & 0.387 $\pm$ 0.003 & \textbf{0.621 $\pm$ 0.017} & 0.596 $\pm$ 0.020 & 0.577 $\pm$ 0.013 & 0.587 $\pm$ 0.008 & 0.578 $\pm$ 0.009 & 0.563 $\pm$ 0.008 & \textbf{0.5215} \\
$r=16$ & 0.400 $\pm$ 0.005 & \textbf{0.387 $\pm$ 0.004} & \textbf{0.389 $\pm$ 0.004} & 0.602 $\pm$ 0.027 & \textbf{0.602 $\pm$ 0.009} & 0.572 $\pm$ 0.017 & 0.568 $\pm$ 0.009 & \textbf{0.582 $\pm$ 0.007} & 0.572 $\pm$ 0.019 & 0.5194 \\
\bottomrule
\end{tabular}%
}
\end{table*}

\myPara{Routing Top-\(k\).}
All tested values of \(k\) lie within 0.27 pp, with \(k=2\) best and \(k=1\)
close behind. Larger \(k\) slightly hurts by mixing in
less relevant adapters from blocks whose regime differs from the test sample.

\begin{table*}[!htbp]
\centering
\caption{Detailed routing top-$k$ sensitivity. The reported configuration uses $k=2$. Each cell is a five-seed mean $\pm$ standard deviation.}
\label{tab:appendix_topk_tb}
\setlength{\tabcolsep}{3.5pt}
\resizebox{\textwidth}{!}{%
\begin{tabular}{lcccccccccc}
\toprule
\multirow{2}{*}{\bf Setting}
& \multicolumn{3}{c}{\bf BCI2a}
& \multicolumn{3}{c}{\bf ISRUC}
& \multicolumn{3}{c}{\bf HMC}
& \multirow{2}{*}{\bf Overall} \\
\cmidrule(lr){2-4} \cmidrule(lr){5-7} \cmidrule(lr){8-10}
& tb6 & tb8 & tb10 & tb6 & tb8 & tb10 & tb6 & tb8 & tb10 & \\
\midrule
$k=1$ & \textbf{0.399 $\pm$ 0.007} & \textbf{0.388 $\pm$ 0.003} & 0.387 $\pm$ 0.004 & 0.618 $\pm$ 0.015 & 0.591 $\pm$ 0.023 & 0.574 $\pm$ 0.015 & \textbf{0.588 $\pm$ 0.007} & \textbf{0.579 $\pm$ 0.013} & 0.558 $\pm$ 0.009 & 0.5203 \\
$k=2$ & 0.399 $\pm$ 0.006 & 0.386 $\pm$ 0.002 & 0.387 $\pm$ 0.003 & \textbf{0.621 $\pm$ 0.017} & \textbf{0.596 $\pm$ 0.020} & \textbf{0.577 $\pm$ 0.013} & 0.587 $\pm$ 0.008 & 0.578 $\pm$ 0.009 & 0.563 $\pm$ 0.008 & \textbf{0.5215} \\
$k=3$ & 0.397 $\pm$ 0.006 & 0.384 $\pm$ 0.005 & 0.387 $\pm$ 0.004 & 0.616 $\pm$ 0.018 & 0.595 $\pm$ 0.020 & 0.572 $\pm$ 0.010 & 0.580 $\pm$ 0.011 & 0.574 $\pm$ 0.008 & 0.564 $\pm$ 0.005 & 0.5189 \\
$k=4$ & 0.398 $\pm$ 0.006 & 0.383 $\pm$ 0.004 & \textbf{0.388 $\pm$ 0.003} & 0.616 $\pm$ 0.017 & 0.594 $\pm$ 0.022 & 0.570 $\pm$ 0.009 & 0.580 $\pm$ 0.012 & 0.576 $\pm$ 0.010 & 0.564 $\pm$ 0.004 & 0.5188 \\
All contexts & 0.398 $\pm$ 0.006 & 0.384 $\pm$ 0.005 & 0.387 $\pm$ 0.003 & 0.616 $\pm$ 0.017 & 0.593 $\pm$ 0.022 & 0.569 $\pm$ 0.009 & 0.580 $\pm$ 0.012 & 0.574 $\pm$ 0.009 & \textbf{0.565 $\pm$ 0.004} & 0.5184 \\
\bottomrule
\end{tabular}%
}
\end{table*}

\myPara{EMA Weight.}
All values \(\beta\leq0.9\) form a plateau between 0.5193 and 0.5229. Values
\(\beta\geq0.99\) drop to 0.5022--0.5065, mostly on the sleep datasets. With
\(\beta=1\), the snapshot never moves away from the head at the start of the
block and thus carries no information about the block itself. This drop
confirms that the snapshot must capture the current block.

\begin{table*}[!htbp]
\centering
\caption{Detailed EMA-weight sensitivity for the temporal head ensemble across the nine dataset--granularity settings. The reported configuration uses $\beta=0.9$. Each cell is a five-seed mean $\pm$ standard deviation, and bold marks the best setting per column.}
\label{tab:appendix_ema_tb}
\setlength{\tabcolsep}{3.5pt}
\resizebox{\textwidth}{!}{%
\begin{tabular}{lcccccccccc}
\toprule
\multirow{2}{*}{\bf Setting}
& \multicolumn{3}{c}{\bf BCI2a}
& \multicolumn{3}{c}{\bf ISRUC}
& \multicolumn{3}{c}{\bf HMC}
& \multirow{2}{*}{\bf Overall} \\
\cmidrule(lr){2-4} \cmidrule(lr){5-7} \cmidrule(lr){8-10}
& tb6 & tb8 & tb10 & tb6 & tb8 & tb10 & tb6 & tb8 & tb10 & \\
\midrule
$\beta=0$ & 0.398 $\pm$ 0.006 & 0.382 $\pm$ 0.004 & 0.387 $\pm$ 0.002 & 0.623 $\pm$ 0.021 & 0.586 $\pm$ 0.019 & 0.577 $\pm$ 0.013 & 0.581 $\pm$ 0.007 & 0.579 $\pm$ 0.008 & 0.560 $\pm$ 0.012 & 0.5193 \\
$\beta=0.1$ & 0.398 $\pm$ 0.006 & 0.383 $\pm$ 0.004 & 0.386 $\pm$ 0.002 & 0.622 $\pm$ 0.021 & 0.587 $\pm$ 0.019 & 0.577 $\pm$ 0.013 & 0.582 $\pm$ 0.007 & 0.579 $\pm$ 0.008 & 0.561 $\pm$ 0.012 & 0.5194 \\
$\beta=0.2$ & 0.398 $\pm$ 0.007 & 0.383 $\pm$ 0.005 & 0.386 $\pm$ 0.002 & 0.619 $\pm$ 0.022 & 0.587 $\pm$ 0.019 & 0.578 $\pm$ 0.013 & 0.583 $\pm$ 0.007 & 0.579 $\pm$ 0.008 & 0.562 $\pm$ 0.012 & 0.5195 \\
$\beta=0.3$ & 0.399 $\pm$ 0.006 & 0.383 $\pm$ 0.004 & 0.388 $\pm$ 0.003 & 0.618 $\pm$ 0.020 & 0.589 $\pm$ 0.019 & 0.578 $\pm$ 0.014 & 0.584 $\pm$ 0.007 & 0.579 $\pm$ 0.009 & 0.563 $\pm$ 0.012 & 0.5199 \\
$\beta=0.4$ & 0.398 $\pm$ 0.006 & 0.383 $\pm$ 0.004 & 0.388 $\pm$ 0.004 & 0.620 $\pm$ 0.020 & 0.590 $\pm$ 0.019 & 0.579 $\pm$ 0.016 & 0.585 $\pm$ 0.006 & 0.580 $\pm$ 0.009 & 0.564 $\pm$ 0.012 & 0.5208 \\
$\beta=0.5$ & 0.398 $\pm$ 0.006 & 0.383 $\pm$ 0.004 & 0.388 $\pm$ 0.005 & 0.623 $\pm$ 0.016 & 0.591 $\pm$ 0.020 & 0.578 $\pm$ 0.015 & 0.587 $\pm$ 0.006 & 0.581 $\pm$ 0.008 & 0.566 $\pm$ 0.012 & 0.5217 \\
$\beta=0.6$ & 0.398 $\pm$ 0.006 & 0.384 $\pm$ 0.004 & 0.388 $\pm$ 0.004 & 0.623 $\pm$ 0.015 & 0.592 $\pm$ 0.019 & 0.578 $\pm$ 0.015 & 0.587 $\pm$ 0.007 & \textbf{0.581 $\pm$ 0.009} & 0.566 $\pm$ 0.013 & 0.5220 \\
$\beta=0.7$ & 0.399 $\pm$ 0.006 & 0.383 $\pm$ 0.003 & 0.388 $\pm$ 0.005 & 0.623 $\pm$ 0.015 & 0.594 $\pm$ 0.019 & 0.578 $\pm$ 0.015 & \textbf{0.589 $\pm$ 0.008} & 0.581 $\pm$ 0.009 & \textbf{0.567 $\pm$ 0.011} & 0.5224 \\
$\beta=0.8$ & \textbf{0.399 $\pm$ 0.005} & 0.384 $\pm$ 0.004 & \textbf{0.389 $\pm$ 0.005} & 0.624 $\pm$ 0.015 & 0.596 $\pm$ 0.020 & \textbf{0.580 $\pm$ 0.015} & 0.589 $\pm$ 0.006 & 0.579 $\pm$ 0.012 & 0.567 $\pm$ 0.010 & \textbf{0.5229} \\
$\beta=0.85$ & 0.399 $\pm$ 0.006 & 0.384 $\pm$ 0.003 & 0.388 $\pm$ 0.004 & \textbf{0.625 $\pm$ 0.014} & \textbf{0.597 $\pm$ 0.020} & 0.579 $\pm$ 0.014 & 0.587 $\pm$ 0.006 & 0.578 $\pm$ 0.010 & 0.565 $\pm$ 0.009 & 0.5224 \\
$\beta=0.9$ & 0.399 $\pm$ 0.006 & \textbf{0.386 $\pm$ 0.002} & 0.387 $\pm$ 0.003 & 0.621 $\pm$ 0.017 & 0.596 $\pm$ 0.020 & 0.577 $\pm$ 0.013 & 0.587 $\pm$ 0.008 & 0.578 $\pm$ 0.009 & 0.563 $\pm$ 0.008 & 0.5215 \\
$\beta=0.99$ & 0.397 $\pm$ 0.009 & 0.380 $\pm$ 0.004 & 0.383 $\pm$ 0.002 & 0.611 $\pm$ 0.016 & 0.564 $\pm$ 0.017 & 0.552 $\pm$ 0.012 & 0.556 $\pm$ 0.010 & 0.564 $\pm$ 0.010 & 0.552 $\pm$ 0.004 & 0.5065 \\
$\beta=0.999$ & 0.394 $\pm$ 0.007 & 0.379 $\pm$ 0.004 & 0.382 $\pm$ 0.002 & 0.602 $\pm$ 0.018 & 0.559 $\pm$ 0.017 & 0.548 $\pm$ 0.011 & 0.551 $\pm$ 0.009 & 0.562 $\pm$ 0.010 & 0.546 $\pm$ 0.002 & 0.5027 \\
$\beta=1$ & 0.394 $\pm$ 0.006 & 0.379 $\pm$ 0.003 & 0.382 $\pm$ 0.002 & 0.600 $\pm$ 0.018 & 0.559 $\pm$ 0.016 & 0.548 $\pm$ 0.011 & 0.551 $\pm$ 0.009 & 0.561 $\pm$ 0.010 & 0.546 $\pm$ 0.002 & 0.5022 \\
\bottomrule
\end{tabular}%
}
\end{table*}

\myPara{Synthetic Features.}
All tested \(K_{\mathrm{syn}}\) give overall means between 0.5152 and 0.5231,
well above the 0.4956 of the strongest causal baseline. Consolidation thus
needs no careful tuning of the pseudo-feature budget.

\begin{table*}[!htbp]
\centering
\caption{Sensitivity to the synthetic-feature count per block--class distribution across the nine dataset--granularity settings. The reported configuration uses $K_{\mathrm{syn}}=64$. Each cell is a five-seed mean $\pm$ standard deviation, and bold marks the best setting per column.}
\label{tab:appendix_syn_tb}
\setlength{\tabcolsep}{3.5pt}
\resizebox{\textwidth}{!}{%
\begin{tabular}{lcccccccccc}
\toprule
\multirow{2}{*}{\bf Setting}
& \multicolumn{3}{c}{\bf BCI2a}
& \multicolumn{3}{c}{\bf ISRUC}
& \multicolumn{3}{c}{\bf HMC}
& \multirow{2}{*}{\bf Overall} \\
\cmidrule(lr){2-4} \cmidrule(lr){5-7} \cmidrule(lr){8-10}
& tb6 & tb8 & tb10 & tb6 & tb8 & tb10 & tb6 & tb8 & tb10 & \\
\midrule
$K_{\mathrm{syn}}=16$ & 0.398 $\pm$ 0.005 & 0.381 $\pm$ 0.006 & 0.388 $\pm$ 0.004 & 0.622 $\pm$ 0.025 & \textbf{0.611 $\pm$ 0.019} & \textbf{0.580 $\pm$ 0.015} & 0.593 $\pm$ 0.011 & 0.576 $\pm$ 0.009 & 0.558 $\pm$ 0.025 & \textbf{0.5231} \\
$K_{\mathrm{syn}}=32$ & 0.400 $\pm$ 0.010 & 0.384 $\pm$ 0.008 & 0.388 $\pm$ 0.009 & 0.612 $\pm$ 0.013 & 0.596 $\pm$ 0.008 & 0.564 $\pm$ 0.008 & 0.583 $\pm$ 0.013 & 0.567 $\pm$ 0.018 & 0.561 $\pm$ 0.009 & 0.5172 \\
$K_{\mathrm{syn}}=48$ & 0.399 $\pm$ 0.004 & 0.383 $\pm$ 0.006 & 0.389 $\pm$ 0.006 & 0.617 $\pm$ 0.018 & 0.600 $\pm$ 0.016 & 0.572 $\pm$ 0.006 & \textbf{0.593 $\pm$ 0.005} & 0.575 $\pm$ 0.006 & 0.566 $\pm$ 0.016 & 0.5216 \\
$K_{\mathrm{syn}}=64$ & 0.399 $\pm$ 0.006 & 0.386 $\pm$ 0.002 & 0.387 $\pm$ 0.003 & 0.621 $\pm$ 0.017 & 0.596 $\pm$ 0.020 & 0.577 $\pm$ 0.013 & 0.587 $\pm$ 0.008 & \textbf{0.578 $\pm$ 0.009} & 0.563 $\pm$ 0.008 & 0.5215 \\
$K_{\mathrm{syn}}=80$ & \textbf{0.402 $\pm$ 0.007} & 0.382 $\pm$ 0.008 & 0.390 $\pm$ 0.003 & 0.614 $\pm$ 0.019 & 0.597 $\pm$ 0.020 & 0.577 $\pm$ 0.012 & 0.577 $\pm$ 0.018 & 0.578 $\pm$ 0.008 & 0.566 $\pm$ 0.009 & 0.5204 \\
$K_{\mathrm{syn}}=96$ & 0.395 $\pm$ 0.007 & 0.378 $\pm$ 0.009 & 0.389 $\pm$ 0.004 & 0.599 $\pm$ 0.010 & 0.578 $\pm$ 0.019 & 0.574 $\pm$ 0.013 & 0.592 $\pm$ 0.024 & 0.578 $\pm$ 0.009 & \textbf{0.567 $\pm$ 0.010} & 0.5166 \\
$K_{\mathrm{syn}}=112$ & 0.398 $\pm$ 0.007 & 0.384 $\pm$ 0.007 & 0.387 $\pm$ 0.005 & 0.603 $\pm$ 0.005 & 0.586 $\pm$ 0.022 & 0.570 $\pm$ 0.009 & 0.588 $\pm$ 0.021 & 0.571 $\pm$ 0.007 & 0.550 $\pm$ 0.009 & 0.5152 \\
$K_{\mathrm{syn}}=128$ & 0.396 $\pm$ 0.007 & \textbf{0.388 $\pm$ 0.009} & \textbf{0.391 $\pm$ 0.005} & \textbf{0.628 $\pm$ 0.024} & 0.591 $\pm$ 0.012 & 0.579 $\pm$ 0.011 & 0.577 $\pm$ 0.025 & 0.575 $\pm$ 0.007 & 0.555 $\pm$ 0.013 & 0.5199 \\
\bottomrule
\end{tabular}%
}
\end{table*}

\myPara{Defaults.}
The default LoRA rank \(r=8\) and routing value \(k=2\) achieve the best
overall averages. Moderate EMA weights form a broad plateau, with
\(\beta=0.8\) obtaining the highest mean and the reported \(\beta=0.9\)
remaining close. Very slow EMA updates (\(\beta\geq0.99\)) consistently reduce
performance on the sleep-staging datasets. The synthetic-feature sweep is
non-monotonic: \(K_{\mathrm{syn}}=16\) gives the highest overall mean, while the
reported \(K_{\mathrm{syn}}=64\) is within \(0.0016\). Consequently, the
reported configuration should be interpreted as a fixed robust setting rather
than the per-dataset optimum of every sweep.

\FloatBarrier
\section{Additional Loss-Landscape Visualizations}
\label{app:landscape}

\begin{figure}[!htbp]
    \centering
    \begin{minipage}[t]{0.49\linewidth}
        \centering
        \includegraphics[width=\linewidth]{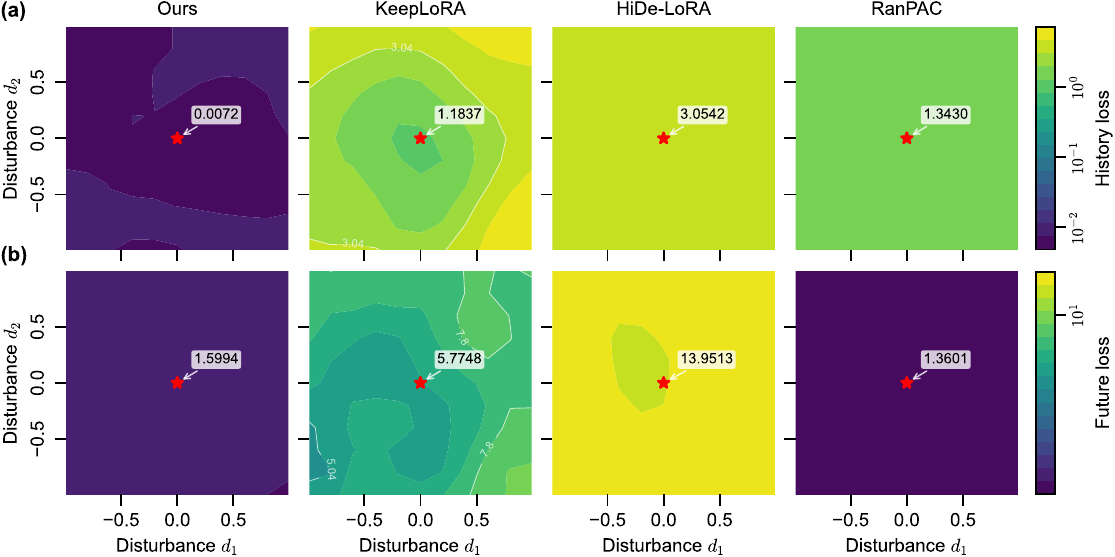}
        \caption{Loss landscapes on BCI2a tb10 (subject A09, seed 2024, fourth
        rolling origin). Rows show history and future losses, and columns
        compare ROSA with the baselines of \cref{fig:landscape}.}
        \label{fig:supp_landscape_bci2a}
    \end{minipage}\hfill
    \begin{minipage}[t]{0.49\linewidth}
        \centering
        \includegraphics[width=\linewidth]{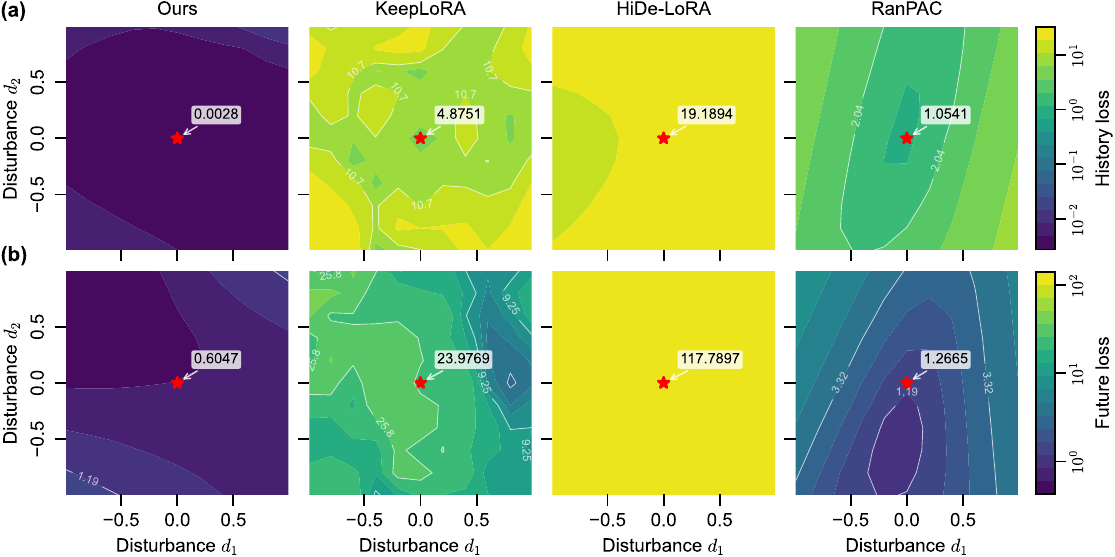}
        \caption{Loss landscapes on ISRUC tb10 (subject sub25, seed 2024, fourth
        rolling origin). Rows, columns, and perturbation scale follow
        \cref{fig:supp_landscape_bci2a}, and ROSA again attains the lowest losses.}
        \label{fig:supp_landscape_isruc}
    \end{minipage}
\end{figure}

The landscapes perturb only the parameters that each method learns. For ROSA,
these are the adapters of the seen slots and the online head. For RanPAC, whose
optimizer-visible parameter count is zero, they are the weights of its
closed-form ridge head. Each landscape averages 10 pairs of random directions,
and each direction is norm-matched per tensor rather than filter-normalized.
\cref{tab:hessian} lists the Hessian traces of the HMC case in the main paper.
\cref{fig:supp_landscape_bci2a,fig:supp_landscape_isruc} provide the
corresponding BCI2a and ISRUC visualizations generated with the same
procedure. Each panel plots the loss on a two-dimensional slice around the
learned solution, marked by the red star, with colors on a logarithmic scale.
The top row uses the history blocks and the bottom row the future block. A low
value at the star surrounded by a wide low-loss basin indicates a flat
optimum. ROSA attains the lowest history loss on both datasets (0.0072
and 0.0028) and the lowest future loss on ISRUC, so its solutions fit both the earlier and the upcoming blocks well.

\myPara{Discussion.}
On BCI2a (\cref{fig:supp_landscape_bci2a}), the history loss of ROSA is
0.0072, compared with 1.18--3.05 for the baselines, and its future loss of
1.60 is far below the 5.77 of KeepLoRA and the 13.95 of HiDe-LoRA. On ISRUC
(\cref{fig:supp_landscape_isruc}), ROSA reaches 0.0028 on history and 0.60 on
the future block, compared with 1.05--19.19 and 1.27--117.79 for the
baselines. Its panels stay dark over most of the slice, so the loss changes
little under perturbation. The Hessian traces in \cref{tab:hessian}
quantify this for HMC. ROSA has traces of 769 and 675, whereas the baselines
reach 1,366--4,342. The low history loss matches the stability claim of
\cref{sec:stability}, since consolidation keeps earlier blocks well fitted
without raw EEG. The low future loss matches the plasticity claim of
\cref{sec:plasticity}, since adaptation transfers to the next unseen block.

\begin{table}[!htbp]
    \centering
    \caption{
        Hessian traces for the HMC loss landscapes in \cref{fig:landscape}. Lower traces indicate flatter local curvature.
    }
    \setlength{\tabcolsep}{8pt}
    \adjustbox{max width=\linewidth}{
    \begin{tabular}{lcccc}
    \toprule
    \bf Loss & \bf ROSA & \bf KeepLoRA & \bf HiDe-LoRA & \bf RanPAC \\
    \midrule
      History & \bf 769 & 4,060 & 4,342 & 1,474 \\
      Future  & \bf 675 & 4,130 & 1,366 & 1,665 \\
    \bottomrule
    \end{tabular}
    }
    \label{tab:hessian}
\end{table}

\FloatBarrier

\end{document}